%% file: main.tex
\documentclass[10pt,twocolumn,letterpaper]{article}

\usepackage[pagenumbers]{cvpr}      
\input{preamble}
\definecolor{cvprblue}{rgb}{0.21,0.49,0.74}
\usepackage[pagebackref,breaklinks,colorlinks,allcolors=cvprblue]{hyperref}
\usepackage[utf8]{inputenc}
\usepackage[T1]{fontenc}
\usepackage{microtype}
\usepackage[ruled,vlined]{algorithm2e}
\DontPrintSemicolon
\usepackage{multirow}
\usepackage{array}
\usepackage{float}
\newcommand{\best}[1]{\colorbox{bestcolor}{#1}}
\newcommand{\second}[1]{\colorbox{secondcolor}{#1}}
\def\confName{CVPR}
\def\confYear{2027}

\definecolor{fovisblue}{RGB}{52,120,246}
\definecolor{darkred}{RGB}{200, 0, 0}
\definecolor{darkyellow}{RGB}{200, 160, 0}
\definecolor{darkgreen}{RGB}{0, 150, 0}
\definecolor{darkgrey}{RGB}{128, 128, 128}
\definecolor{bestcolor}{HTML}{E8FAE8}    
\definecolor{secondcolor}{HTML}{E0EEFA}

\title{
\textcolor{fovisblue}{FOVIS}: \textcolor{fovisblue}{FO}veated \textcolor{fovisblue}{VIS}ion for Ultra-High-Resolution Remote Sensing Reasoning
}
\author{%
\parbox{\dimexpr\textwidth-2\tabcolsep\relax}{\centering
Yunqi~Zhou\textsuperscript{1}\thanks{Equal contribution.}\quad
Chengjie~Jiang\textsuperscript{2}\footnotemark[1]\quad
Haowen~Zheng\textsuperscript{3}\footnotemark[1]\quad
Xitian~Wang\textsuperscript{4}\quad
Shouzheng~Xu\textsuperscript{1}\quad
Zexing~Long\textsuperscript{1}\quad
Letian~Shi\textsuperscript{1}\quad
Xiaofeng~Fan\textsuperscript{1}\quad
Jiafeng~Yan\textsuperscript{1}\quad
Sihang~Zhao\textsuperscript{5}\quad
Chun~Yuan\textsuperscript{2}\thanks{Corresponding author.}\quad
Jing~Li\textsuperscript{5}\footnotemark[2]\\[3pt]
{\normalsize
\mbox{\textsuperscript{1}Central University of Finance and Economics}\quad
\mbox{\textsuperscript{2}Tsinghua University}\quad
\mbox{\textsuperscript{3}Peking University}\quad
\mbox{\textsuperscript{4}China Agricultural University}\quad
\mbox{\textsuperscript{5}East China Normal University}}
}%
}
\begin{document}
\maketitle

\input{sections/abs}
\input{sections/intro}
\input{sections/relatedworks}

\input{sections/method}
\input{sections/experiments}

\input{sections/conclusion}

\input{sections/llm_usage}
\par
{
    \small
    \bibliographystyle{ieeenat_fullname}
    \bibliography{main}
}

\clearpage
\setcounter{page}{1}

\setcounter{section}{0}
\setcounter{figure}{0}
\setcounter{table}{0}
\setcounter{algocf}{0} 

\renewcommand{\thepage}{S\arabic{page}}
\renewcommand{\thesection}{S\arabic{section}}
\renewcommand{\thefigure}{S\arabic{figure}}
\renewcommand{\thetable}{S\arabic{table}}
\renewcommand{\thealgocf}{S\arabic{algocf}}

\def\theHsection{supp.\arabic{section}}
\def\theHfigure{supp.\arabic{figure}}
\def\theHtable{supp.\arabic{table}}
\def\theHalgocf{supp.\arabic{algocf}}

\maketitlesupplementary
\input{sections/X_suppl}

\end{document}

%% file: sections/abs.tex
\begin{abstract}
Ultra-high-resolution remote sensing reasoning poses a distinctive challenge for foundation models: critical evidence is often small, sparse, and spatially distributed across a broad visual field. Answering such questions requires not only locating task-relevant regions, but also integrating them according to the intent of the question. Many existing approaches rely on early token pruning or post-hoc test-time refinement, potentially discarding useful evidence before reasoning or introducing additional visual exploration during inference.
In this work, we present \textbf{\textcolor{fovisblue}{FOVIS}}, a new framework that enables \emph{native selective computation} for ultra-high-resolution remote sensing imagery. Inspired by human foveal vision, \textbf{\textcolor{fovisblue}{FOVIS}} introduces \textbf{Foveated Attention}, which organizes visual tokens into 2D spatial chunks and focuses computation on a small set of task-relevant ones. At its core, \textbf{Foveal Routing} combines \emph{affinity-based scoring} for query--chunk relevance estimation with \emph{intent-guided scoring} to steer attention toward regions emphasized by the question. This gives the model an intrinsic mechanism to couple visual evidence grounding with reasoning.
To better evaluate this capability, we introduce \textbf{R\textsuperscript{3}-VQA}, a reasoning-oriented visual question answering benchmark for ultra-high-resolution remote sensing, comprising 2K samples across 5 reasoning types. Built on Qwen3-VL-8B, \textbf{\textcolor{fovisblue}{FOVIS}} achieves the highest scores on three existing UHR remote sensing benchmarks and \textbf{R\textsuperscript{3}-VQA}, and improves the four-benchmark average by 18.7\% relative to its base model, while maintaining competitive inference efficiency. The code is publicly available at \url{https://github.com/kiki-zyq/FOVIS}.
\end{abstract}

%% file: sections/intro.tex
\section{Introduction}
\label{sec:intro}

Ultra-high-resolution (UHR) remote sensing imagery provides a broad visual field together with fine-grained local details, making it possible to study complex visual understanding over large geographic scenes~\citep{LRSVQA,mmerealword,xlrs,GUSO,rs-opsd}. At the same time, it also poses a fundamental challenge for foundation models: useful evidence is often sparse and scattered across the image, while the input is too large to process uniformly at full fidelity. Many remote sensing tasks, including small-object recognition~\citep{r2cnn}, relation understanding, and disaster assessment~\citep{BDANet}, require the model to preserve global context while attending to only a few task-critical regions. 
This challenge becomes even sharper in question answering, especially for reasoning-heavy cases where the answer depends on jointly interpreting multiple distant regions rather than identifying a single salient target~\cite{grasp,geopixel}.

\begin{figure*}[t]
    \centering
    \includegraphics[width=\textwidth]{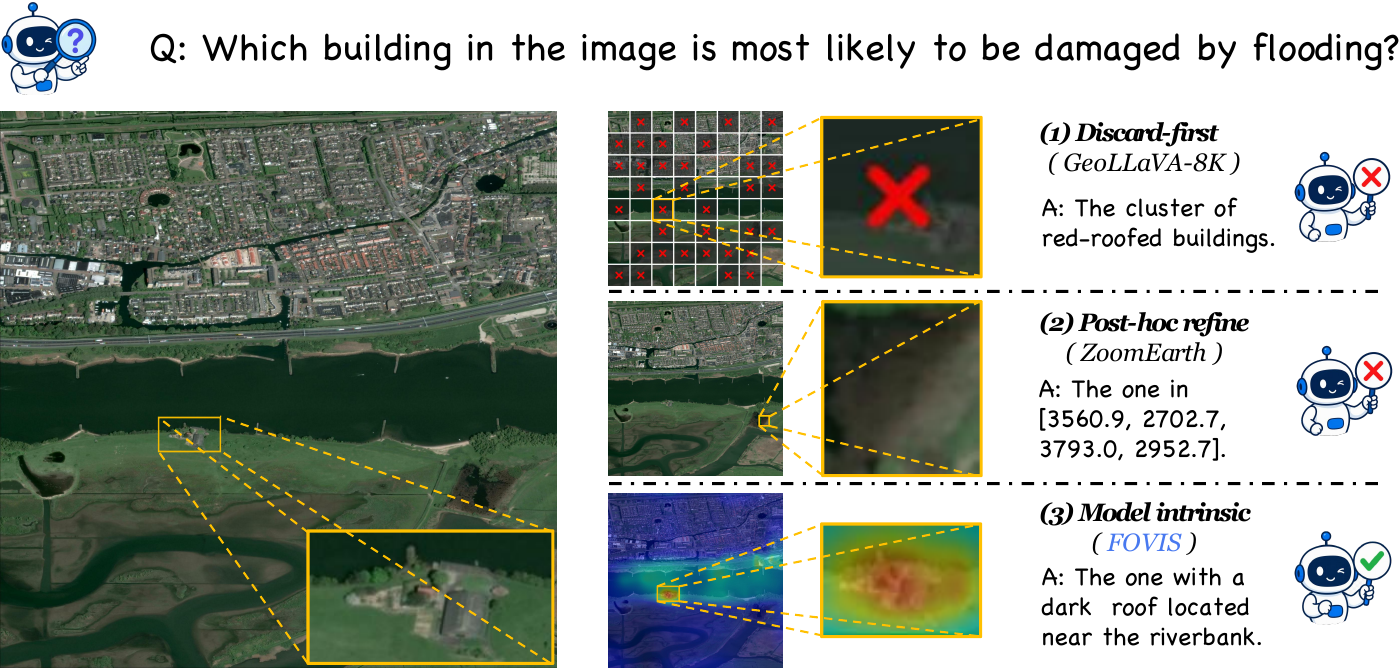}
    \caption{
    \textbf{Comparison of two existing paradigms with FOVIS for UHR remote sensing VQA.}
    Given a reasoning-heavy question, \emph{discard-first} methods may remove visually inconspicuous but crucial regions before reasoning, while \emph{post-hoc refinement} methods may zoom into task-irrelevant areas. In contrast, \textbf{\textcolor{fovisblue}{FOVIS}} learns an intrinsic selective computation mechanism that concentrates attention on sparse but question-relevant evidence, enabling more accurate reasoning over large visual fields.
    }
    \label{fig:intro}
\end{figure*}

Recent multimodal large language models (MLLMs) have shown promising capabilities in remote sensing interpretation, but they remain poorly equipped for UHR imagery. Most existing remote sensing foundation models operate at fixed input resolutions~\citep{RSLLaVA,geochat,earthgpt,vhm}, making them difficult to apply directly to native UHR imagery; meanwhile, directly applying dense self-attention to large visual token sequences is computationally prohibitive due to its quadratic complexity. 
As shown in Fig.~\ref{fig:intro}, existing efforts to address this problem include two representative paradigms. The first is a \emph{discard-first} paradigm: token pruning methods remove or compress visual tokens before reasoning to reduce computation~\citep{geollava8k,LRSVQA,uhrbat,rsprune}. While effective for filtering obviously redundant content, this strategy becomes unreliable for reasoning-heavy questions, where the model may need to perform internal inference before determining which regions are truly important. In UHR remote sensing VQA, a region that appears irrelevant under local similarity may later become crucial once the model relates it to other distant evidence and the question context.
The second is a \emph{post-hoc refinement} paradigm: these methods refine attention at test time through external procedures. Some search for, retrieve, or organize candidate regions~\citep{ZoomSearch,imagerag,weaveearth}, while others train the model to predict bounding boxes and then continue refining from those localized regions~\citep{zoomearth}. Although effective in some cases, these approaches rely on additional inference-time computation or auxiliary workflows to improve performance, rather than equipping the model with an intrinsic mechanism for selective computation.
This naturally raises a key question: \textbf{can a foundation model develop an intrinsic ability to allocate computation to sparse but crucial evidence embedded in large-scale remote sensing imagery?}

We answer this question with \textbf{\textcolor{fovisblue}{FOVIS}}, a new framework for UHR remote sensing reasoning built around \textbf{Foveated Attention}. Our design is inspired by human foveal vision~\citep{foveal_vision}, in which the visual system does not process the entire field with equal precision, but instead uses peripheral perception to guide high-acuity fixation toward a small number of informative regions. Analogously, \textbf{\textcolor{fovisblue}{FOVIS}} first organizes visual tokens into 2D spatial chunks as candidate units of fixation, and then concentrates exact attention computation on only a few task-relevant ones. At the core of this mechanism is \textbf{Foveal Routing}, which combines two complementary cues for selecting where to focus. The first is \emph{affinity-based scoring}, which resembles stimulus-driven attention: regions whose visual content appears relevant to the current context are more likely to attract computation. The second is \emph{intent-guided scoring}, which resembles task-driven attention: the question provides a goal that steers the model toward regions that may be inconspicuous but necessary for answering. In this way, \textbf{\textcolor{fovisblue}{FOVIS}} equips the model with \emph{native selective computation}: it does not prematurely discard context, nor does it rely on repeated test-time refinement, but learns to allocate attention intrinsically during the reasoning process.

Built on Qwen3-VL-8B~\citep{qwen3vl}, \textbf{\textcolor{fovisblue}{FOVIS}} achieves state-of-the-art performance across three existing UHR remote sensing VQA benchmarks~\citep{xlrs,mmerealword,LRSVQA}, improving over the base model by 38.2\% on MME-RealWorld-RS, 4.9\% on LRS-VQA, and 18.2\% on XLRS-Bench. Meanwhile, FOVIS reduces end-to-end latency by 4.3\% and prefill latency by 35.8\% at $10\mathrm{K}\times10\mathrm{K}$ resolution. To further evaluate this capability in more challenging settings, we introduce \textbf{R\textsuperscript{3}-VQA}, a reasoning-oriented VQA benchmark for ultra-high-resolution remote sensing, comprising 2K samples across 5 reasoning types: causal, counterfactual, spatial relation, comparative, and predictive reasoning. On \textbf{R\textsuperscript{3}-VQA}, \textbf{\textcolor{fovisblue}{FOVIS}} further improves over the base model by 12.1\%. These results suggest that \emph{native selective computation} is an effective paradigm for both perceptual understanding and multi-step reasoning in ultra-high-resolution remote sensing.
Our main contributions are summarized as follows:

\begin{itemize}
\item To assess model capabilities in UHR remote sensing reasoning, we introduce \textbf{R\textsuperscript{3}-VQA}, a reasoning-oriented benchmark designed to evaluate five types of reasoning over sparse and spatially distributed visual evidence.
\item We propose \textbf{\textcolor{fovisblue}{FOVIS}}, a new framework built on \textbf{Foveated Attention}, which enables native selective computation over UHR imagery through \textbf{Foveal Routing} with affinity-based scoring and intent-guided scoring.
\item Benefiting from its model-intrinsic ability to route computation during inference, \textbf{\textcolor{fovisblue}{FOVIS}} achieves state-of-the-art performance on all four benchmarks, improving the four-benchmark average by 18.7\% relative to its base model while maintaining competitive inference efficiency.
\end{itemize}

%% file: sections/relatedworks.tex
\section{Related Work}
\label{sec:Related_Work}

UHR remote sensing VQA is often treated as a sparse evidence localization problem: a large image contains massive context, while the answer may depend on a tiny target object or a small task-relevant region. Existing benchmarks have therefore emphasized whether a model can locate the correct visual evidence under extreme image scale, especially for perception-oriented questions where identifying the target object or region is often sufficient for answering~\citep{xlrs,LRSVQA,mmerealword}. This has led to two representative solution paradigms. The first is the \emph{discard-first} paradigm, which assumes that redundant regions in UHR images distract model attention, and therefore removes, compresses, or selects visual tokens before they are fed into the reasoning model. The second is the \emph{post-hoc refinement} paradigm, which treats UHR understanding as a difficult localization process and improves reliability by repeatedly searching, zooming, or retrieving candidate regions at inference time. 

\subsection{Discard-first Paradigm}
\label{sec:Discard-first}

Representative methods under the discard-first paradigm are token pruning methods, which reduce computation by removing or compressing visual tokens before the main reasoning process. GeoLLaVA-8K~\citep{geollava8k} starts from the observation that UHR remote sensing images contain large amounts of redundant background content, while semantically useful information is often concentrated in a small set of object-centric tokens. It therefore introduces Background Token Pruning to suppress redundant background tokens and Anchored Token Selection to preserve object-centric evidence, enabling remote sensing MLLMs to scale toward 8K-resolution inputs. Luo et al.~\citep{LRSVQA} focus on the trade-off between visual detail preservation and computational cost. To address this issue, they construct a Dynamic Image Pyramid and design a text-aware Region Focus Module, which progressively selects relevant image tiles and prunes visual tokens in a coarse-to-fine manner. UHR-BAT~\citep{uhrbat} uses query-guided multi-scale importance estimation and region-wise token preservation and merging to retain informative visual evidence under an explicit token budget.

\subsection{Post-hoc Refinement Paradigm}
\label{sec:post-hoc_refinement}

The post-hoc refinement paradigm improves UHR image understanding by introducing additional visual exploration procedures during inference. Tool-augmented methods such as ZoomEarth~\citep{zoomearth} and GeoEyes~\citep{geoeyes} allow MLLMs to actively crop or zoom into potentially informative regions. ZoomEarth formulates UHR geospatial VQA as an active perception problem and trains an adaptive cropping-and-zooming framework with supervised fine-tuning and reinforcement learning. GeoEyes further studies the ``thinking-with-images'' setting, where MLLMs invoke zoom-in tools to gather visual evidence, and introduces staged training with a UHR Chain-of-Zoom dataset and an agentic reinforcement learning objective to improve evidence-grounded zooming behavior.

Another line of post-hoc refinement methods performs search or retrieval over image regions. ZoomSearch~\citep{ZoomSearch} decouples ``where to look'' from ``how to answer'' by performing hierarchical search over image patches to localize query-relevant regions, and then reassembling the selected patches into a layout-preserving canvas for answer prediction. ImageRAG~\citep{imagerag} reformulates UHR remote sensing image analysis as a retrieval-augmented visual context selection problem, where relevant regions are retrieved and provided to the model as focused visual evidence. WeaveEarth~\citep{weaveearth} constructs a compact evidence set under global context constraints and organizes selected regions with spatial metadata and relative topology for reasoning with a frozen VLM.

%% file: sections/method.tex
\section{Method}
\label{sec:method}

\subsection{Method Formulation}
\label{sec:method_formulation}

Given a UHR remote sensing image $\mathbf{I}$ and an input text $\mathbf{t}$, we encode them into a packed token sequence $\mathbf{X} = (\mathbf{x}_1,\dots,\mathbf{x}_N),$
which consists of a visual-token subset $\mathbf{X}^{\mathrm{vis}}$ and a text-token subset $\mathbf{X}^{\mathrm{txt}}$ arranged in their original order. At transformer layer $m$, this packed sequence is represented as a unified multimodal latent sequence $\mathbf{Z}^{(m)} = (\mathbf{z}^{(m)}_1,\dots,\mathbf{z}^{(m)}_N),$
from which the query, key, and value vectors are obtained through the standard attention projections~\citep{attention}, $\mathbf{Q}^{(m)} = \mathbf{Z}^{(m)} W_Q, \mathbf{K}^{(m)} = \mathbf{Z}^{(m)} W_K, \mathbf{V}^{(m)} = \mathbf{Z}^{(m)} W_V.$
All routing and attention computations in our method are defined on this layer-wise multimodal representation.
We further partition the packed sequence $\mathbf{X}$ into a set of chunks $\mathcal{C} = \{C_1,\dots,C_L\},$ where visual tokens are grouped into 2D spatial chunks and text tokens into contiguous spans, which serve as the basic units for region selection. 

\begin{figure*}[t]
    \centering
    \includegraphics[width=\textwidth]{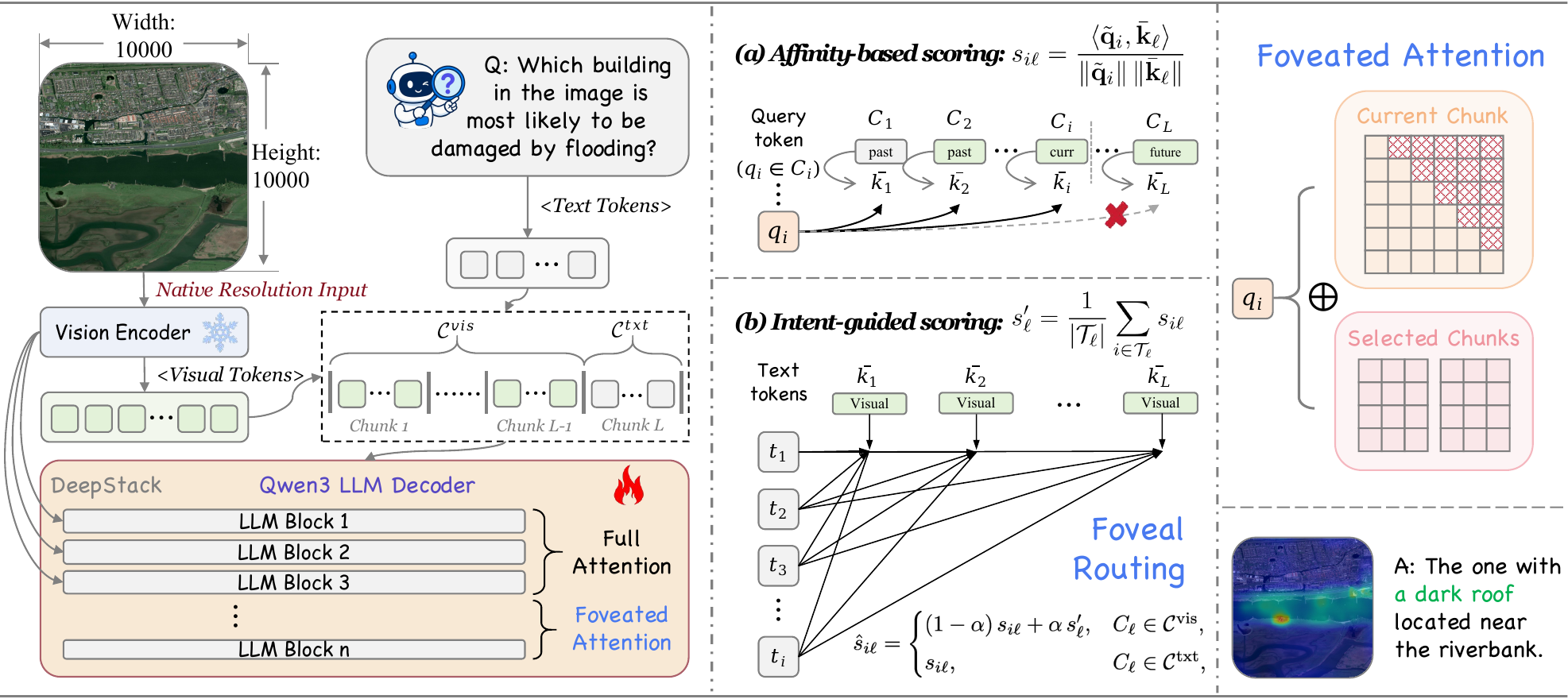}
    \caption{
    Pipeline of \textbf{\textcolor{fovisblue}{FOVIS}}. The left part shows the overall model architecture. The middle part illustrates the \textbf{Foveal Routing} mechanism, including both \emph{affinity-based scoring} and \emph{intent-guided scoring}. The right part shows the mechanism of \textbf{Foveated Attention}.
    }
    \label{fig:framework}
\end{figure*}

Rather than allocating attention computation uniformly over the full sequence, \textbf{\textcolor{fovisblue}{FOVIS}} follows a coarse-to-fine strategy: it first identifies a small set of task-relevant chunks, and then performs exact token-level attention only within the selected regions.
As shown in Figure~\ref{fig:framework}, this coarse-to-fine process is implemented by two components. \textbf{Foveal Routing}, described in Section~\ref{sec:foveal_routing}, performs chunk-level selection by estimating the relevance of each chunk from both content relevance and task intent. \textbf{Foveated Attention}, presented in Section~\ref{sec:foveated_attn}, then performs exact token-level attention within the selected chunks. The pseudocode of the overall algorithm and its interpretation from a mixture-of-experts perspective are provided in the supplementary material.

\subsection{Foveal Routing}
\label{sec:foveal_routing}

Foveal Routing selects relevant context in the chunk space rather than at the token level, which provides two advantages. First, each chunk carries local contextual information and thus forms a more stable unit for region-level relevance estimation. Second, chunk-level routing reduces the search space from $\mathcal{O}(N)$ token candidates to $\mathcal{O}(L)$ chunk candidates, where $L \approx N/c$ when chunks are close to the maximum size $c$.
Since chunk boundaries are aligned with modality transitions, the chunk set is divided into text chunks $\mathcal{C}^{\mathrm{txt}}$ and visual chunks $\mathcal{C}^{\mathrm{vis}}$. Foveal Routing assigns a score to each query--chunk pair by combining content-based affinity with question-aware intent guidance. For simplicity, we omit the layer index below.

\paragraph{Affinity-based scoring.}
We first compute an affinity score that measures the semantic relevance between each query token and each chunk. To avoid the positional bias introduced by RoPE~\citep{rope}, the routing similarity is computed from query and key representations before RoPE is applied. For each chunk $C_\ell$, we obtain a chunk-level key representation by mean-pooling its key vectors:
\begin{equation}
\label{eq:centroid}
    \bar{\mathbf{k}}_\ell
    =
    \frac{1}{|C_\ell|}
    \sum_{j \in C_\ell} \tilde{\mathbf{k}}_j,
\end{equation}
where $\tilde{\mathbf{k}}_j$ denotes the key representation without RoPE. The affinity score between query position $i$ and chunk $C_\ell$ is then defined as
\begin{equation}
\label{eq:affinity}
    s_{i\ell}
    =
    \frac{
        \langle \tilde{\mathbf{q}}_i,\bar{\mathbf{k}}_\ell \rangle
    }{
        \|\tilde{\mathbf{q}}_i\|\,\|\bar{\mathbf{k}}_\ell\|
    },
\end{equation}
where $\tilde{\mathbf{q}}_i$ is the query representation without RoPE. To preserve causality, $C_\ell$ is routable to query position $i$ only when the entire chunk lies in the past of that query; otherwise, $s_{i\ell}$ is masked out.



\paragraph{Intent-guided scoring.}
While the affinity score captures the relevance between an individual query token and each chunk, UHR remote sensing VQA also requires a higher-level signal that reflects the task intent expressed by the input text. We obtain this signal by using text-token queries to probe visual chunks, producing a question-induced prior over $\mathcal{C}^{\mathrm{vis}}$.

Formally, let $\mathcal{T}$ denote the set of text-token positions. For each visual chunk $C_\ell \in \mathcal{C}^{\mathrm{vis}}$, its intent-guided score is defined by aggregating the affinity scores assigned by valid text-token queries:
\begin{equation}
\label{eq:intent_score}
    s'_\ell
    =
    \frac{1}{|\mathcal{T}_\ell|}
    \sum_{i \in \mathcal{T}_\ell} s_{i\ell},
    \qquad
    \mathcal{T}_\ell = \{\, i \in \mathcal{T} \mid s_{i\ell} \neq -\infty \,\}.
\end{equation}
This score indicates how strongly the input text emphasizes visual chunk $C_\ell$ as potentially relevant evidence. In implementation, these text-to-visual affinity scores are reused from Eq.~\eqref{eq:affinity}, avoiding additional similarity computation.

\paragraph{Final routing score.}
Both text and visual chunks can serve as routed context, but intent guidance is applied only to visual chunks since it is designed to steer visual evidence selection. Therefore, we define the final routing score as
\begin{equation}
\label{eq:routing}
    \hat{s}_{i\ell}
    =
    \begin{cases}
    (1-\alpha)\,s_{i\ell} + \alpha\,s'_\ell, & C_\ell \in \mathcal{C}^{\mathrm{vis}},\\[4pt]
    s_{i\ell}, & C_\ell \in \mathcal{C}^{\mathrm{txt}},
    \end{cases}
\end{equation}
where $\alpha \in [0,1]$ controls the strength of intent guidance. During fine-tuning, we disable intent guidance ($\alpha=0$) and route solely by affinity. For each query position $i$, the top-$k$ chunks under $\hat{s}_{i\ell}$ form the routed chunk set $\mathcal{R}(i)$, which is used for subsequent Foveated Attention.

\subsection{Foveated Attention}
\label{sec:foveated_attn}

Given the chunks selected by Foveal Routing, Foveated Attention performs exact token-level attention over the resulting token support. For a query token at position $i$, let $C(i)$ denote the chunk containing it, and let $\mathcal{R}(i)$ denote the set of additional chunks selected by the routing schedule according to the top-$k$ routing scores in Eq.~\eqref{eq:routing}. The effective attention support of token $i$ is then defined as
\begin{equation}
\label{eq:attn_support}
    \mathcal{S}(i)
    =
    C(i)\ \cup\ \bigcup_{C \in \mathcal{R}(i)} C.
\end{equation}
That is, each query always attends to all tokens in its own chunk, and may additionally attend to other tokens in a small number of selected non-local chunks.

Let $\mathbf{q}_i^{(m)}$, $\mathbf{k}_j^{(m)}$, and $\mathbf{v}_j^{(m)}$ denote the query, key, and value vectors at layer $m$ and token positions $i$ and $j$, respectively.
Foveated Attention is computed as
\begin{equation}
\label{eq:foveated_attn}
    \mathbf{o}_i^{(m)}
    =
    \sum_{j \in \mathcal{S}(i)}
    \alpha_{ij}^{(m)}\,\mathbf{v}_j^{(m)},
\end{equation}
where
\begin{equation}
\label{eq:foveated_weight}
    \alpha_{ij}^{(m)}
    =
    \frac{
        \exp\!\left((\mathbf{q}_i^{(m)})^\top \mathbf{k}_j^{(m)} / \sqrt{d} + m_{ij}\right)
    }{
        \sum_{j' \in \mathcal{S}(i)}
        \exp\!\left((\mathbf{q}_i^{(m)})^\top \mathbf{k}_{j'}^{(m)} / \sqrt{d} + m_{ij'}\right)
    }.
\end{equation}
Here $m_{ij}$ denotes the causal mask. For tokens within the current chunk $C(i)$, standard causal masking is applied. For tokens in the selected chunks $\mathcal{R}(i)$, no additional masking is required, since Foveal Routing only selects chunks that lie entirely in the past of the current query.

In implementation, we follow MoBA~\citep{moba} to realize Foveated Attention with variable-length FlashAttention~\citep{flashattention}. Specifically, attention over the selected support is decomposed into chunk-wise computations over the current chunk and the routed chunks, and the results are merged in a numerically exact manner. This allows the proposed Foveated Attention to be supported by existing efficient acceleration schemes while remaining equivalent to exact attention over the selected support.

We apply Foveated Attention only to the upper layers of the language model. Specifically, the first three layers retain the original deep-stack fusion~\citep{qwen3vl} and full-attention computation to preserve early vision--language interaction, while all subsequent layers are replaced by Foveated Attention. 

%% file: sections/experiments.tex
\label{sec:r3VQA}

\begin{figure*}[t]
\centering
\includegraphics[width=0.95\linewidth]{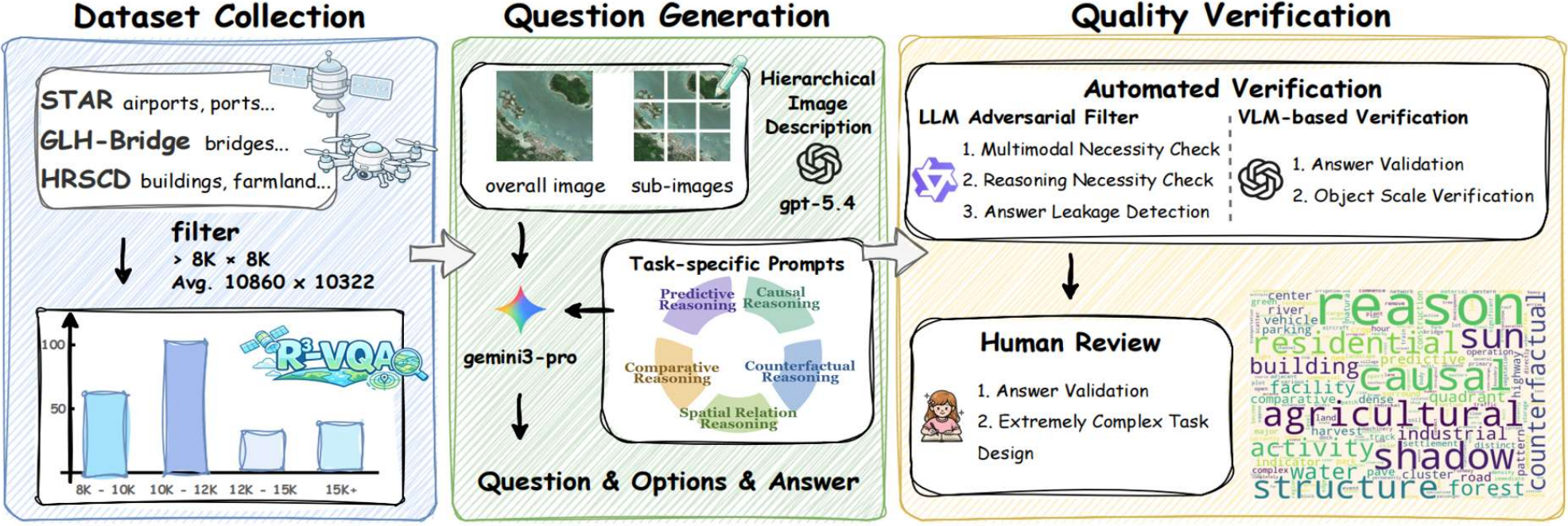}
\caption{Overview of the \textbf{R\textsuperscript{3}-VQA} construction pipeline, comprising dataset collection (\textbf{Left}), question generation (\textbf{Middle}), and quality verification (\textbf{Right}).}
\label{fig:construction}
\end{figure*}

\begin{figure*}[t]
  \centering
  \includegraphics[width=0.95\linewidth]{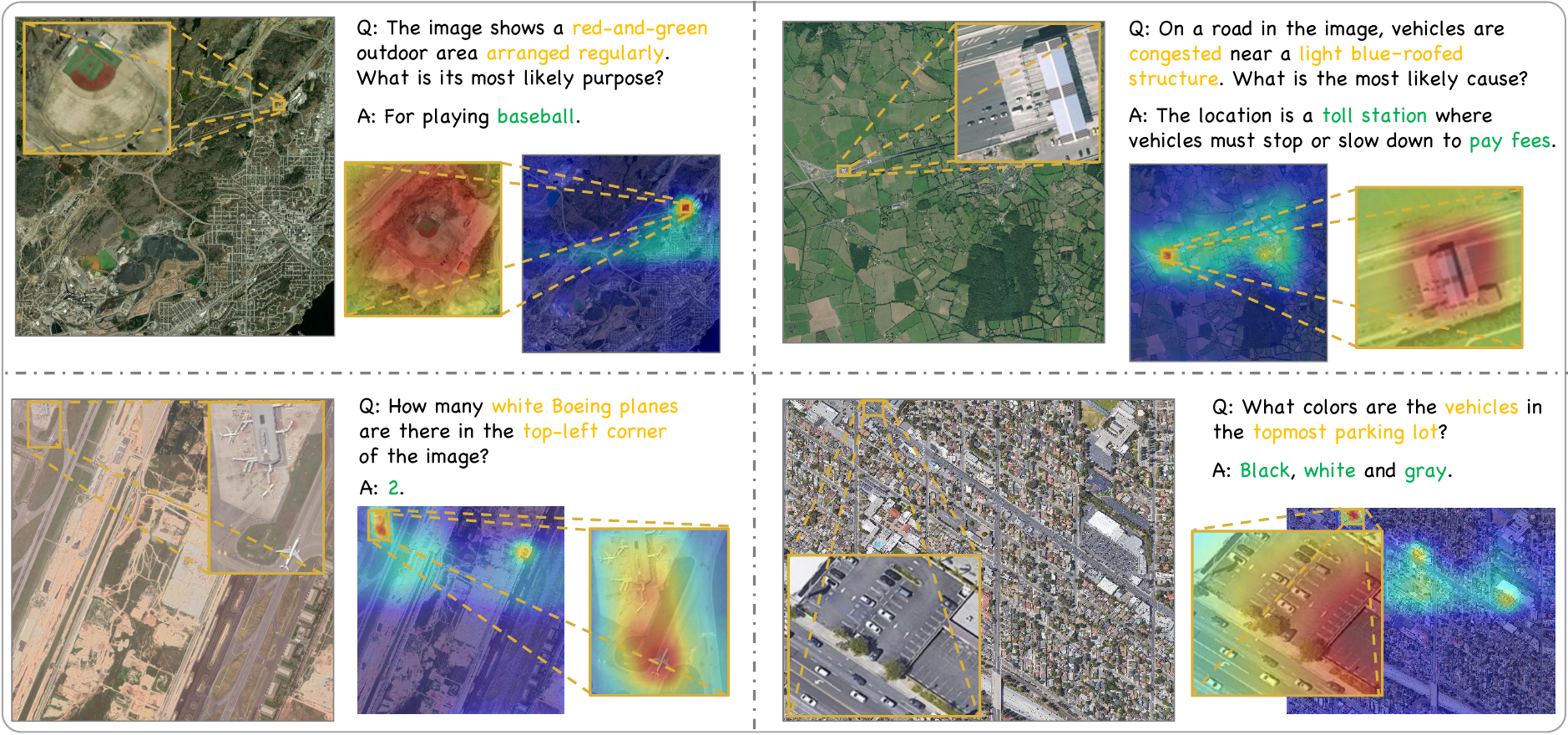}
  \caption{Qualitative results of \textbf{\textcolor{fovisblue}{FOVIS}} on UHR remote sensing VQA. Each example presents the original image, the question-relevant regions, and the corresponding attention heatmaps visualized at the 16th Transformer layer.}
  \label{fig:attn_vis}
\end{figure*}

\begin{table*}[t]
  \caption{
    Comparison of MLLMs on UHR remote sensing VQA benchmarks.
    \best{Green} and \second{Blue} mark the best and second-best results, respectively.
    The improvement row reports the relative change of \textbf{\textcolor{fovisblue}{FOVIS}} over its base model---Qwen3-VL-8B-Instruct.
  }
  \label{tab:model-comparison}
  \centering
  \resizebox{\textwidth}{!}{%
    \begin{tabular}{@{}lcc|cccc|cc@{}}
    \toprule
    Model & Pub. & Backbone & MME-RW-RS & LRS-VQA & XLRS-Bench & R$^3$-VQA & Avg. & Time (s/img) \\
    \midrule
    \multicolumn{9}{l}{\textcolor{gray}{\textit{Closed-source MLLMs}}} \\
    Claude 3.7 Sonnet & -- & -- & 45.7 & 28.4 & 40.5 & 48.5 & 40.8 & -- \\
    GPT-4o~\citep{gpt4o} & -- & -- & 28.2 & 27.1 & 32.4 & 46.3 & 33.5 & -- \\
    Gemini 2.5 Pro~\citep{gemini} & -- & -- & 51.7 & 30.9 & 44.1 & \second{56.4} & \second{45.8} & -- \\
    \midrule
    \multicolumn{9}{l}{\textcolor{gray}{\textit{Open-source MLLMs}}} \\
    LLaVA-OV-7B~\citep{llavaov} & TMLR'25 & LLaVA-OV-7B & 53.3 & 27.3 & 43.4 & 43.5 & 41.9 & 4.33 \\
    Qwen2.5-VL-7B~\citep{qwen2.5vl} & arXiv'25 & Qwen2.5-VL-7B & 41.0 & 29.4 & 47.4 & 49.5 & 41.8 & 2.85 \\
    Qwen3-VL-8B~\citep{qwen3vl} & arXiv'25 & Qwen3-VL-8B & 41.9 & \second{32.5} & 50.5 & 50.6 & 43.9 & 4.97 \\
    InternVL3-8B~\citep{internvl3} & arXiv'25 & InternVL3-8B & 55.0 & 29.2 & 45.6 & 52.3 & 45.5 & 3.15 \\
    \midrule
    \multicolumn{9}{l}{\textcolor{gray}{\textit{Remote sensing MLLMs}}} \\
    GeoChat~\citep{geochat} & CVPR'24 & LLaVA-v1.5-7B & 28.1 & 19.5 & 22.9 & 43.1 & 28.4 & 1.03 \\
    VHM~\citep{vhm} & AAAI'25 & Vicuna-7B & 24.1 & 26.7 & 32.8 & 44.3 & 32.0 & 2.72 \\
    \midrule
    \multicolumn{9}{l}{\textcolor{gray}{\textit{Remote sensing UHR VQA Methods}}} \\
    GeoLLaVA-8K~\citep{geollava8k} & NeurIPS'25 & LongVA-7B & 28.4 & 25.8 & \second{51.5} & 46.7 & 38.1 & 3.21 \\
    UHR-BAT~\citep{uhrbat} & ICML'26 & LongVA-7B & 33.3 & 20.0 & 48.6 & 45.8 & 36.9 & 7.52 \\
    ZoomSearch~\citep{ZoomSearch} & arXiv'25 & LLaVA-OV-7B & \second{57.6} & 30.2 & 48.0 & 46.1 & 45.5 & 57.48 \\
    WeaveEarth~\citep{weaveearth} & MM'26 & Qwen3-VL-8B & 47.2 & 31.3 & 49.5 & 47.7 & 43.9 & 9.39 \\
    ZoomEarth~\citep{zoomearth} & CVPR'26 & Qwen2.5-VL-3B & 44.0 & 21.6 & 39.2 & 43.6 & 37.1 & 14.67 \\
    \midrule
    \textbf{\textcolor{fovisblue}{FOVIS}}
    & -- & Qwen3-VL-8B
    & \best{57.9}
    & \best{34.1}
    & \best{59.7}
    & \best{56.7}
    & \best{52.1}
    & 4.87 \\
    \textit{Improvement}
    & -- & --
    & \textcolor{red}{+38.2\%}
    & \textcolor{red}{+4.9\%}
    & \textcolor{red}{+18.2\%}
    & \textcolor{red}{+12.1\%}
    & \textcolor{red}{+18.7\%}
    & \textcolor{red}{$\downarrow$2.0\%} \\
    \bottomrule
  \end{tabular}
  }
\end{table*}

\section{Experiments}
\label{sec:experiments}

\subsection{Experimental Settings}
\label{sec:impl}

\paragraph{Implementation Details.} \textbf{\textcolor{fovisblue}{FOVIS}} is built on Qwen3-VL-8B-Instruct~\citep{qwen3vl}. We freeze the vision encoder and the vision-language projector, and fine-tune only the language model using LoRA~\citep{lora} with rank $r=64$. All training runs are conducted on 4$\times$H100 GPUs with DeepSpeed ZeRO-2 and bf16 training. We use an effective global batch size of 16 and a learning rate of $2\times10^{-5}$. Training is performed for 1 epoch with intent guidance disabled ($\alpha=0$). Unless otherwise specified, the chunk size and routing budget are set to $c=256$ and $k=3$, respectively. During inference, we enable intent guidance with $\alpha=0.3$.

\paragraph{Training Data.} We perform supervised fine-tuning on HighRS-VQA and SuperRS-VQA released by GeoLLaVA-8K~\citep{geollava8k}. HighRS-VQA contains $\sim69$K samples with an average image resolution of $2000\times1912$, while SuperRS-VQA contains $\sim12$K samples with an average image resolution of $8376\times8376$.

\paragraph{Evaluation Settings.}
We evaluate \textbf{\textcolor{fovisblue}{FOVIS}} on three existing UHR remote sensing VQA benchmarks, namely XLRS-Bench~\citep{xlrs}, LRS-VQA~\citep{LRSVQA}, and MME-RealWorld-RS~\citep{mmerealword}, and further validate it on our newly proposed R\textsuperscript{3}-VQA. XLRS-Bench contains UHR remote sensing images with an average resolution of about $8500 \times 8500$ and covers 16 sub-tasks, of which 13 are VQA tasks evaluated in this work. LRS-VQA includes 1,657 images with resolutions from 1,024 to 27,328 pixels and 7,333 open-ended QA pairs across 8 categories. MME-RealWorld-RS is the remote sensing subset of MME-RealWorld, containing 1,298 images with resolutions from 689 to 11,500 pixels and 3,738 single-choice questions on color, count, and position. R\textsuperscript{3}-VQA is our reasoning-oriented UHR remote sensing benchmark, with an average resolution of $10{,}860 \times 10{,}322$ and five reasoning question types.

Our baselines span four groups. (1) Closed-source MLLMs: GPT-4o~\citep{gpt4o}, Gemini-2.5-Pro~\citep{gemini}, and Claude-3.7-Sonnet. (2) Open-source general-purpose MLLMs: LLaVA-OV-7B~\citep{llavaov}, Qwen2.5-VL-7B~\citep{qwen2.5vl}, Qwen3-VL-8B~\citep{qwen3vl}, and InternVL3-8B~\citep{internvl3}. (3) Remote sensing MLLMs: GeoChat~\citep{geochat} and VHM~\citep{vhm}. (4) Remote sensing UHR VQA methods: GeoLLaVA-8K~\citep{geollava8k}, UHR-BAT~\citep{uhrbat}, ZoomSearch~\citep{ZoomSearch}, WeaveEarth~\citep{weaveearth}, and ZoomEarth~\citep{zoomearth}.

\subsection{\texorpdfstring{R\textsuperscript{3}-VQA}{R3-VQA} Benchmark}

Existing UHR remote sensing VQA benchmarks mainly emphasize perception-oriented understanding. Although XLRS includes reasoning-type questions, most models perform better on its reasoning tasks than on perceptual ones, as shown in the supplementary material. To better evaluate reasoning-intensive tasks involving small and spatially distributed visual evidence, we introduce \textbf{R\textsuperscript{3}-VQA}, a \textbf{R}easoning-oriented UH\textbf{R} \textbf{R}emote sensing VQA benchmark. It contains 2,000 multiple-choice questions from images collected from STAR~\citep{star}, GLH-Bridge~\citep{GLH-Bridge}, and HRSCD~\citep{HRSCD}, with an average resolution of $10{,}860 \times 10{,}322$ pixels. 
\textbf{R\textsuperscript{3}-VQA} covers five task types: \emph{causal reasoning} for identifying the underlying causes of observed phenomena; \emph{counterfactual reasoning} for inferring scene changes under hypothetical modifications; \emph{spatial relation reasoning} for resolving positional, directional, and topological relations among distributed targets; \emph{comparative reasoning} for comparing attributes such as quantity, density, scale, or activity across multiple instances; and \emph{predictive reasoning} for extrapolating near-future outcomes from visible evidence.

The construction of R\textsuperscript{3}-VQA follows the three-stage pipeline shown in Figure~\ref{fig:construction}. 
First, we filter the collected images by removing those below $8\mathrm{K}\times8\mathrm{K}$ pixels to ensure sufficient spatial complexity. Second, we generate questions in a description-guided manner: GPT-5.4~\citep{gpt5} is used to produce hierarchical descriptions from both the full image and its $3\times3$ sub-images, capturing global context and local small-target details. These descriptions are then combined with task-specific prompts for the five reasoning types and provided to Gemini-3-Pro to generate question-option-answer triplets. Third, we apply a two-tier verification process. Qwen-3-32B~\citep{qwen3} is used as an adversarial LLM filter to remove questions that do not require visual input, lack multi-step reasoning, or contain answer leakage. GPT-5.4 is further used for VLM-based verification to check answer consistency and object scale. Finally, all remaining samples undergo human review to verify correctness and refine a subset of questions toward higher difficulty. Five annotators specializing in remote sensing or multimodal learning received one week of task-specific training, and each remaining candidate was independently reviewed by two annotators. Accept/reject decisions yielded 96.5\% observed agreement and a Krippendorff's $\alpha$ of 0.81; only questions accepted by both annotators were retained.

\begin{figure}[ht]
    \centering
    \includegraphics[width=\linewidth]{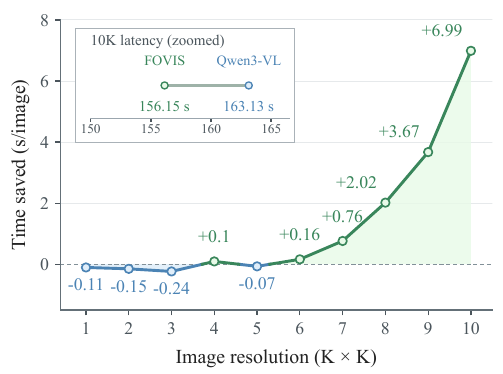}
    \caption{
        End-to-end latency savings of FOVIS relative to Qwen3-VL-8B.
        Positive values indicate time savings, while negative values indicate additional latency.
    }
    \label{fig:efficiency}
\end{figure}

\subsection{Qualitative Results}

Figure~\ref{fig:attn_vis} visualizes attention heatmaps of selected chunks at the 16th Transformer layer. In the top-left case, \textbf{\textcolor{fovisblue}{FOVIS}} focuses on a tiny red–green diamond-shaped field to infer a baseball-field purpose. In the top-right, it localizes a light-blue-roofed toll station and relates it to vehicle congestion, indicating causal evidence localization. The bottom-left shows attention to the top-left airfield region to count white Boeing planes, following the spatial constraint. In the bottom-right, it attends to the specified parking lot to resolve fine-grained vehicle colors. 
These cases suggest that \textbf{\textcolor{fovisblue}{FOVIS}} does not merely attend to visually salient regions, but routes computation according to the question intent. The selected chunks often correspond to small, sparse, and task-relevant evidence, providing intuitive evidence for the effectiveness of intrinsic selective computation.

\begin{table*}[t]
  \caption{Ablation study on the core designs of \textbf{\textcolor{fovisblue}{FOVIS}}.}
  \label{tab:framework}
  \centering
  \footnotesize
  \setlength{\tabcolsep}{4pt}
  \begin{tabular*}{\textwidth}{@{\extracolsep{\fill}}lcccccccccccccc@{}}
    \toprule
    Model & OC & RC & OLUC & RLUC & OCC & OCL & OMS & OSR & AD & ECR & RP & RCCD & CCR & Avg. \\
    \midrule
    Qwen3-VL-8B & 23.3 & \second{45.0} & 20.0 & 82.0 & \second{45.9} & \second{44.4} & 66.7 & 30.6 & \second{74.0} & 79.0 & 42.0 & \second{48.3} & \second{55.0} & 50.5 \\
    +LoRA & \best{35.0} & 43.0 & \best{43.0} & \best{85.5} & 42.8 & 39.6 & 68.3 & 36.4 & 71.0 & 81.0 & \best{61.0} & \best{51.7} & 49.0 & 54.4 \\
    +Foveated Attention & \second{33.3} & \best{48.0} & \second{42.0} & \best{85.5} & 43.9 & 39.6 & \second{85.0} & \second{39.6} & \second{74.0} & \second{82.0} & \second{59.0} & \best{51.7} & \best{56.0} & \second{56.9} \\
    +Intent-guided scoring & 28.3 & \best{48.0} & 40.0 & \second{84.0} & \best{63.7} & \best{55.8} & \best{86.7} & \best{43.6} & \best{76.0} & \best{86.0} & \best{61.0} & 46.7 & \best{56.0} & \best{59.7} \\
    \bottomrule
  \end{tabular*}
\end{table*}

\begin{table*}[t]
  \caption{Ablation study of chunk shape.}
  \label{tab:chunk-shape}
  \centering
  \footnotesize
  \setlength{\tabcolsep}{4pt}
  \begin{tabular*}{\textwidth}{@{\extracolsep{\fill}}lcccccccccccccc@{}}
    \toprule
    Chunk shape & OC & RC & OLUC & RLUC & OCC & OCL & OMS & OSR & AD & ECR & RP & RCCD & CCR & Avg. \\
    \midrule
    Strip & \second{25.0} & \second{47.0} & \best{40.0} & \best{84.5} & \second{42.6} & \second{37.6} & \second{71.7} & \second{38.6} & \second{70.0} & \second{82.0} & \second{59.0} & \best{50.0} & \best{57.0} & \second{54.2} \\
    2D spatial & \best{28.3} & \best{48.0} & \best{40.0} & \second{84.0} & \best{63.7} & \best{55.8} & \best{86.7} & \best{43.6} & \best{76.0} & \best{86.0} & \best{61.0} & \second{46.7} & \second{56.0} & \best{59.7} \\
    \bottomrule
  \end{tabular*}
\end{table*}

\subsection{Quantitative Results}

As shown in Table~\ref{tab:model-comparison}, \textbf{\textcolor{fovisblue}{FOVIS}} ranks first among the compared methods on all four benchmarks, reaching 57.9\% on MME-RW-RS, 34.1\% on LRS-VQA, 59.7\% on XLRS-Bench, and 56.7\% on R\textsuperscript{3}-VQA. Compared with its base model Qwen3-VL-8B, it improves by 38.2\%, 4.9\%, 18.2\%, and 12.1\% on the four benchmarks, respectively, yielding an 18.7\% relative improvement in the four-benchmark average. The gains are particularly pronounced on XLRS-Bench and R\textsuperscript{3}-VQA, both of which include reasoning-oriented tasks. This suggests that the native selective computation mechanism is especially beneficial when the model needs to locate and integrate sparse evidence during reasoning.


\paragraph{Efficiency.}
As shown in Table~\ref{tab:model-comparison}, \textbf{\textcolor{fovisblue}{FOVIS}} achieves an inference time of 4.87 s/img on a single NVIDIA H100 GPU, slightly faster than its base model, Qwen3-VL-8B-Instruct (4.97 s/img), and substantially faster than search-based methods such as ZoomSearch and ZoomEarth. To further examine how its efficiency varies with image resolution, we evaluate both models on each XLRS-Bench image at resolutions ranging from $1\mathrm{K}\times1\mathrm{K}$ to $10\mathrm{K}\times10\mathrm{K}$, measuring end-to-end latency from image loading to final text output. As shown in Figure~\ref{fig:efficiency}, latency differences remain small and fluctuate around zero at lower resolutions, while the latency savings of \textbf{\textcolor{fovisblue}{FOVIS}} increase steadily from $6\mathrm{K}$ onward. At $10\mathrm{K}\times10\mathrm{K}$, \textbf{\textcolor{fovisblue}{FOVIS}} reduces end-to-end latency by 6.99 seconds per image and language-model prefill latency by 35.8\% relative to its base model. Together, these results demonstrate that \textbf{\textcolor{fovisblue}{FOVIS}} improves UHR remote sensing VQA accuracy while maintaining competitive inference efficiency, with greater latency savings at higher resolutions.



\subsection{Ablation Studies}
\label{sec:ablation}

We conduct ablation studies on XLRS-Bench using Qwen3-VL-8B as the base model. The supplementary material provides further ablations on layer assignment, intent-guidance strength $\alpha$, the effect of RoPE on affinity scoring, chunk size $c$, and routing budget $k$.

\paragraph{Core design analysis.}
Table~\ref{tab:framework} presents ablations on the core designs of \textbf{\textcolor{fovisblue}{FOVIS}}. LoRA fine-tuning improves the base Qwen3-VL-8B from 50.5\% to 54.4\%, providing a fine-tuned reference without architectural modification. Introducing Foveated Attention with affinity-based routing further improves the average accuracy to 56.9\%, indicating that selective computation over routed chunks benefits UHR remote sensing understanding. Incorporating intent-guided scoring achieves the best performance of 59.7\%, showing that the question-induced prior provides complementary guidance to content-based affinity and helps allocate computation to more task-relevant evidence.
\paragraph{Chunk shape.}
Table~\ref{tab:chunk-shape} compares two strategies for chunking visual tokens. The strip configuration follows the chunking scheme used for text tokens, dividing visual tokens into fixed-size contiguous chunks along the packed sequence. In contrast, the 2D spatial configuration groups visual tokens into aspect-ratio-aware spatial blocks, allowing each chunk-level key to summarize a compact spatial neighborhood. Switching from strip to 2D spatial chunking improves average accuracy from 54.2\% to 59.7\%, suggesting that spatially coherent chunks better capture local visual semantics and support more effective routing.


%% file: sections/conclusion.tex
\section{Conclusion}
\label{sec:conclusion}

In this work, we present \textbf{\textcolor{fovisblue}{FOVIS}}, a framework for UHR remote sensing VQA that focuses on identifying and reasoning over sparse yet critical evidence in large visual fields. Unlike existing approaches that rely on explicit relevance estimation, additional search procedures, or inference-time tool calls, \textbf{\textcolor{fovisblue}{FOVIS}} internalizes selective attention allocation as an intrinsic model capability, enabling the model to adaptively focus on question-relevant visual information without external intervention. Specifically, \textbf{\textcolor{fovisblue}{FOVIS}} introduces \textbf{Foveated Attention} as an intrinsic selective computation mechanism. Through \textbf{Foveal Routing}, the model selects meaningful chunks based on affinity-based relevance and intent-guided question priors, and then performs exact token-level attention over the selected support.
To evaluate reasoning over small and spatially distributed evidence, we introduce a reasoning-oriented benchmark, \textbf{R\textsuperscript{3}-VQA}. Experiments demonstrate that \textbf{\textcolor{fovisblue}{FOVIS}} achieves state-of-the-art performance while maintaining competitive efficiency. Ablation studies further show that foveated selective computation and intent-guided routing contribute to improved VQA performance. These results suggest that native selective computation is a promising direction for building remote sensing foundation models capable of reasoning over UHR visual contexts.

%% file: sections/llm_usage.tex
\section*{LLM Usage Statement}

OpenAI Codex was used to assist with LaTeX formatting, English-language editing, and consistency checks of the manuscript. During the construction of R\textsuperscript{3}-VQA, GPT-5.4 was used to generate hierarchical image descriptions and verify answer correctness and object scale; Gemini-3-Pro was used to generate question--option--answer triplets; and Qwen-3-32B was used to screen for multimodal necessity, reasoning necessity, and answer leakage.

%% file: sections/X_suppl.tex
\section{\texorpdfstring{\textbf{R\textsuperscript{3}-VQA}}{R3-VQA} Benchmark Details}
\label{app:benchmark_details}
\renewcommand{\floatpagefraction}{0.8}
\renewcommand{\dblfloatpagefraction}{0.8}

\subsection{Data Source Description}
\label{app:benchmark_data}

\textbf{R\textsuperscript{3}-VQA} is constructed from three UHR remote sensing data sources: STAR~\citep{star}, GLH-Bridge~\citep{GLH-Bridge}, and HRSCD~\citep{HRSCD}. These datasets provide diverse aerial and satellite scenes with rich spatial layouts, dense small objects, and heterogeneous land-cover patterns, making them suitable for evaluating reasoning over fine-grained and spatially distributed visual evidence.

\paragraph{STAR.}
STAR is a dataset designed for scene graph generation in UHR satellite imagery. It covers 11 complex geospatial scenarios closely associated with human activities, such as airports, ports, power stations, construction sites, sports facilities, service areas, toll stations, traffic bridges, and dams. With spatial resolutions ranging from 0.15 m to 1.0 m, image sizes up to $27{,}860 \times 31{,}096$ pixels, and more than 210K object instances, STAR provides rich spatial layouts and diverse human-activity-related scenes.

\paragraph{GLH-Bridge.}
GLH-Bridge is a large-scale dataset for holistic bridge detection in UHR remote sensing imagery. It contains 6,000 images sampled from diverse geographic locations worldwide, with a ground sampling distance ranging from 0.3 m to 1.0 m. Image sizes range from $2{,}048 \times 2{,}048$ to $16{,}384 \times 16{,}384$ pixels, and the dataset includes 59,737 manually annotated bridge instances. Its coverage of vegetation, dry riverbeds, roads, and other transportation contexts introduces rich waterside scenes with diverse surrounding structures.

\paragraph{HRSCD.}
HRSCD is a large-scale dataset designed for semantic change detection in UHR remote sensing imagery. It contains 291 coregistered RGB aerial image pairs of $10{,}000 \times 10{,}000$ pixels at a spatial resolution of 0.5 m, acquired around 2005/2006 and 2012 from regions in France. The images span multiple land-cover types, including artificial surfaces, agricultural areas, forests, wetlands, and water, offering broad scene contexts for reasoning over land-cover composition and human-environment interactions.

\subsection{Full Data Generation Pipeline}
\label{app:benchmark_pipeline}

This subsection details the construction process of \textbf{R\textsuperscript{3}-VQA}, including image filtering, hierarchical description generation, question generation, automatic verification, and human review.
\begin{figure*}[tp]
    \centering
    \includegraphics[width=\textwidth]{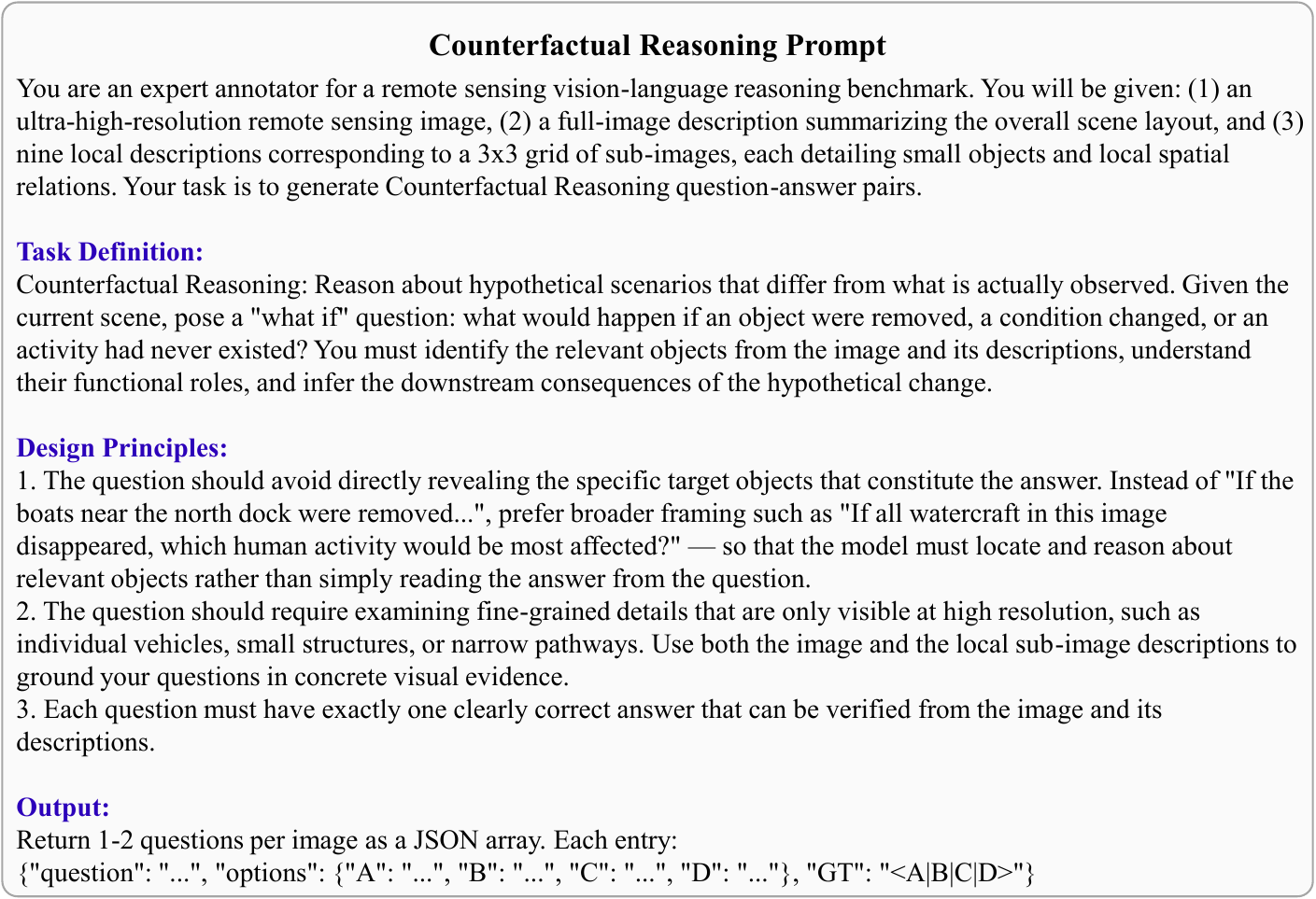}
    \caption{The prompt used for generating counterfactual reasoning question-answer pairs in UHR remote sensing images.}
    \label{fig:prompt_cf}
\end{figure*}

\paragraph{Image filtering and preprocessing.}
Reasoning over UHR remote sensing imagery requires a sufficiently broad and visually informative field of view, where task-relevant evidence may be small, sparse, and spatially separated. Therefore, we first collect images from the three data sources described above and remove images with resolutions lower than $8\mathrm{K}\times8\mathrm{K}$ pixels. We further filter out visually homogeneous images, such as those dominated by a single land-cover type, and retain images with rich scene composition, clear small-object details, complex spatial layouts, and distributed visual evidence. After filtering, we obtain 200 images with an average resolution of $10{,}860 \times 10{,}322$ pixels, which serve as the visual basis for question generation.

\paragraph{Training data decontamination.}
To prevent train--test image overlap, we cross-checked the 200 selected images against HighRS-VQA and SuperRS-VQA, the training datasets used for FOVIS fine-tuning. All training samples associated with images appearing in R$^3$-VQA were excluded from fine-tuning, ensuring image-level separation between the training and evaluation data.

\paragraph{Hierarchical description generation.}
Direct question generation from a full UHR image is challenging because small but critical objects may be overlooked, while relying only on cropped regions may lose the global layout and long-range spatial relationships. To preserve both global context and local details, we generate hierarchical descriptions for each retained image. GPT-5.4 first produces a full-image description that summarizes the overall scene layout, major land-cover types, and salient structures. We then divide the image into $3\times3$ non-overlapping sub-images and ask GPT-5.4 to describe each sub-image separately, focusing on small objects, local spatial relations, and region-specific visual details. The full-image description and the nine local descriptions are then combined as textual evidence for subsequent question generation.

\paragraph{Question generation.}
Based on the hierarchical descriptions, we design task-specific prompts for the five reasoning types: causal, counterfactual, spatial relation, comparative, and predictive reasoning. Each prompt specifies the expected reasoning behavior and requires the generated question to rely on visual evidence from one or more regions of the image. An example prompt for counterfactual reasoning is provided in Figure~\ref{fig:prompt_cf}. To avoid shortcut reasoning, we instruct Gemini-3-Pro to generate multiple-choice question-option-answer triplets with plausible distractors, while avoiding explicit answer leakage and ensuring that the questions cannot be answered using commonsense knowledge alone. The generated samples are then passed to the verification stages described below.

\begin{figure*}[tp]
    \centering
    \includegraphics[width=\textwidth]{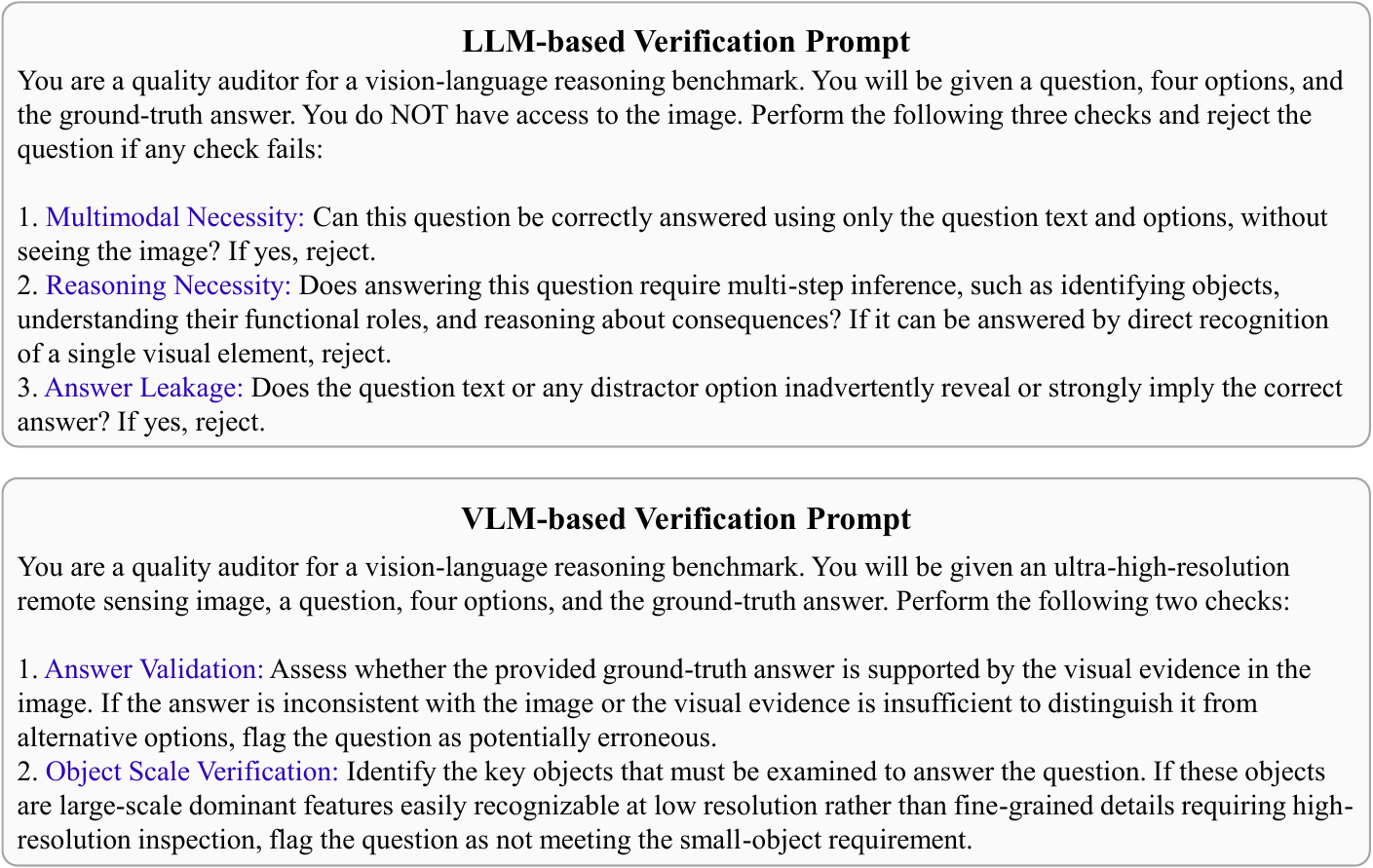}
    \caption{Prompts used in the two-tier automatic verification process, including LLM-based checks, and VLM-based checks.}
    \label{fig:verification_prompt}
\end{figure*}

\paragraph{Automatic verification.}
We apply a two-tier filtering process combining LLM-based and VLM-based verification. The corresponding prompts are shown in Figure~\ref{fig:verification_prompt}. In the first tier, we employ Qwen-3-32B~\citep{qwen3} as an adversarial filter with thinking mode enabled to perform three checks: (1) \textit{multimodal necessity}, which removes questions that can be correctly answered through text-only reasoning without access to the image; (2) \textit{reasoning necessity}, which ensures that each question requires multi-step inference rather than direct perceptual recognition; and (3) \textit{answer leakage detection}, which identifies cases where the correct answer is exposed in the question or answer options. 
In the second tier, we use GPT-5.4 for VLM-based verification with two additional checks: (1) \textit{answer validation}, where the model checks whether the ground-truth answer is supported by visual evidence, flagging unsupported or ambiguous answers as potentially erroneous; and (2) \textit{object scale verification}, which ensures that the queried object occupies a sufficiently small region of the image, requiring fine-grained local perception rather than coarse global understanding.

\begin{figure*}[tp]
    \centering
    \includegraphics[width=\textwidth]{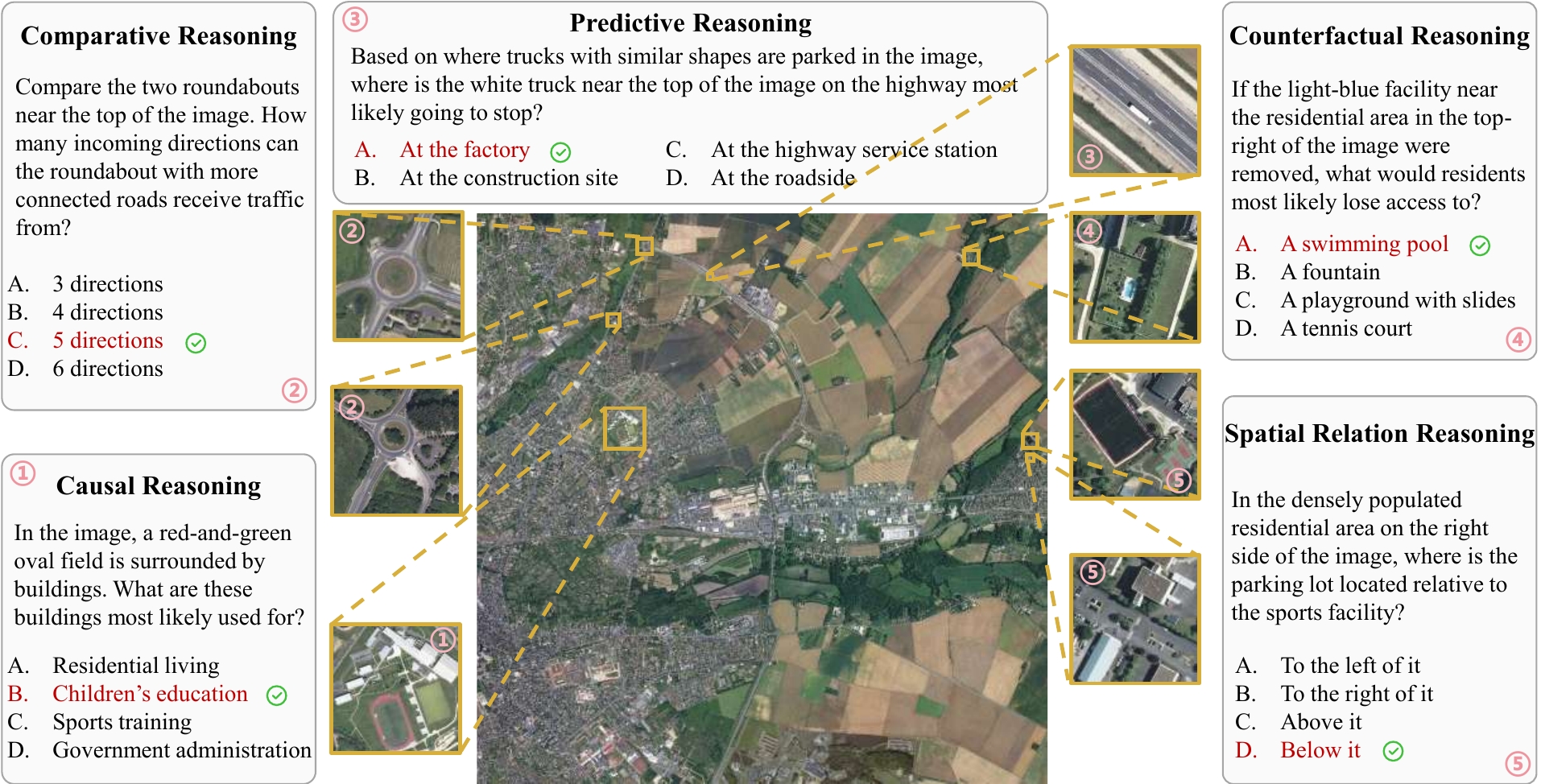}
    \caption{Representative samples from \textbf{R\textsuperscript{3}-VQA}. The benchmark covers five reasoning types over UHR remote sensing imagery.}
    \label{fig:benchmark_samples}
\end{figure*}

\paragraph{Human review and refinement.}
All remaining samples are manually reviewed to verify answer correctness and eliminate residual ambiguities. We further refine a subset of questions within each reasoning type by removing unintended cues, strengthening distractors, and revising questions to involve a larger number of small objects and greater spatial separation between relevant objects.

\subsection{Benchmark Samples}
\label{app:benchmark_samples}

Figure~\ref{fig:benchmark_samples} shows representative examples from \textbf{R\textsuperscript{3}-VQA} across the five reasoning categories: causal, counterfactual, spatial relation, comparative, and predictive reasoning. As indicated by the highlighted local regions, answering these questions requires models to integrate fine-grained visual evidence distributed across different parts of a single UHR image, rather than relying on isolated object recognition or global scene classification.

\section{Algorithmic View and MoE Interpretation}
\label{app:algorithm_moe}

\subsection{Pseudocode of FOVIS}
\label{app:pseudocode}

Algorithm~\ref{alg:fovis} summarizes the computation of \textbf{\textcolor{fovisblue}{FOVIS}}. 
Given a packed multimodal sequence, the model first groups visual tokens into aspect-ratio-aware 2D spatial chunks and text tokens into contiguous chunks. The lower layers retain full attention to preserve early vision--language fusion, while the upper layers apply Foveal Routing followed by Foveated Attention.

\subsection{FOVIS as a Content-level Mixture-of-Experts}
\label{app:moe_interpretation}

\textbf{\textcolor{fovisblue}{FOVIS}} can also be interpreted from a mixture-of-experts perspective. Conventional MoE models route each token to a small number of parameterized experts, such as feed-forward networks, and activate only the selected experts for computation. In contrast, \textbf{\textcolor{fovisblue}{FOVIS}} performs a form of content-level expert routing: the experts are not separate parameter modules, but modality-aligned chunks in the packed multimodal sequence. Each chunk serves as an evidence expert that can provide visual or textual context to the current query token.
Under this interpretation, the query token corresponds to the routed input, Foveal Routing acts as the router, and the chunk set $\mathcal{C}$ forms the expert pool. The affinity-based score $s_{i\ell}$ measures the query-specific preference for expert chunk $C_\ell$, while the intent-guided score $s'_\ell$ provides a question-induced prior over visual experts. The final routing score $\hat{s}_{i\ell}$ then determines which chunk experts are activated for each query. Foveated Attention performs exact token-level attention only within the activated experts, together with the current local chunk.

This content-level MoE interpretation clarifies how \textbf{\textcolor{fovisblue}{FOVIS}} differs from prior remote sensing UHR VQA paradigms. Discard-first methods remove visual evidence before reasoning, which can be viewed as disabling candidate evidence experts before routing is completed. Post-hoc refinement methods rely on external search or tool-use workflows to locate candidate evidence after inference has begun. In contrast, \textbf{\textcolor{fovisblue}{FOVIS}} integrates expert selection into the transformer attention process: selected chunks define the attention support for each query, and standard softmax attention is computed over this support. In this way, sparse expert activation corresponds to dynamically selecting task-relevant evidence regions from a large visual field.

\begin{algorithm}[tp]
\fontsize{8pt}{9.8pt}\selectfont
\caption{\textbf{\textcolor{fovisblue}{FOVIS}}}
\label{alg:fovis}
\KwIn{UHR image $\mathbf{I}$, input text $\mathbf{t}$, chunk size $c$, routing budget $k$, intent weight $\alpha$, number of full-attention layers $n$}
\KwOut{Updated multimodal representation}

Encode $\mathbf{I}$ and $\mathbf{t}$ into a packed token sequence $\mathbf{X}=(\mathbf{x}_1,\dots,\mathbf{x}_N)$\;

Partition visual tokens into aspect-ratio-aware 2D spatial
chunks $\mathcal{C}^{\mathrm{vis}}$, and text tokens into
contiguous chunks $\mathcal{C}^{\mathrm{txt}}$; form
$\mathcal{C}=\mathcal{C}^{\mathrm{vis}}\cup
\mathcal{C}^{\mathrm{txt}}$ with $|C_\ell|\leq c$\;
Initialize the multimodal latent sequence $\mathbf{Z}^{(0)}$ from $\mathbf{X}$\;

\For{$m=0,\ldots,M-1$}{
    Compute $\mathbf{Q}^{(m)}, \mathbf{K}^{(m)}, \mathbf{V}^{(m)}$ from $\mathbf{Z}^{(m)}$ using standard attention projections\;

    \If{$m < n$}{
        Apply standard full attention to preserve early vision--language fusion\;
        Update $\mathbf{Z}^{(m+1)}$\;
    }
    \Else{
        Use query/key representations before RoPE, denoted by $\tilde{\mathbf{Q}}^{(m)}$ and $\tilde{\mathbf{K}}^{(m)}$, for routing\;

        \For{each chunk $C_\ell \in \mathcal{C}$}{
            Compute the chunk centroid
            \[
            \bar{\mathbf{k}}_\ell =
            \frac{1}{|C_\ell|}
            \sum_{j\in C_\ell}\tilde{\mathbf{k}}_j^{(m)}
            \]
        }

        \For{each query position $i$ and each chunk $C_\ell$}{
            Compute the affinity score
            \[
            s_{i\ell}
            =
            \frac{
            \langle \tilde{\mathbf{q}}_i^{(m)}, \bar{\mathbf{k}}_\ell\rangle
            }{
            \|\tilde{\mathbf{q}}_i^{(m)}\|\,\|\bar{\mathbf{k}}_\ell\|
            }
            \]
            Mask $s_{i\ell}$ if $C_\ell$ violates the causal constraint for query $i$\;
        }

        \For{each visual chunk $C_\ell\in\mathcal{C}^{\mathrm{vis}}$}{
            Let $\mathcal{T}_\ell=\{i\in\mathcal{T}\mid s_{i\ell}\neq-\infty\}$\;
            Compute the intent-guided prior
            \[
            s'_\ell =
            \frac{1}{|\mathcal{T}_\ell|}
            \sum_{i\in\mathcal{T}_\ell}s_{i\ell}
            \]
        }

        \For{each query position $i$ and each chunk $C_\ell$}{
            Compute the final routing score
            \[
            \hat{s}_{i\ell}
            =
            \begin{cases}
            (1-\alpha)s_{i\ell}+\alpha s'_\ell, & C_\ell\in\mathcal{C}^{\mathrm{vis}},\\
            s_{i\ell}, & C_\ell\in\mathcal{C}^{\mathrm{txt}}.
            \end{cases}
            \]
        }

        \For{each query position $i$}{
            Select top-$k$ routed chunks $\mathcal{R}(i)$ according to $\hat{s}_{i\ell}$\;
            Define the attention support
            \[
            \mathcal{S}(i)=C(i)\cup\bigcup_{C\in\mathcal{R}(i)}C
            \]
            Compute exact token-level attention over $\mathcal{S}(i)$ with causal masking\;
        }

        Update $\mathbf{Z}^{(m+1)}$ with the Foveated Attention outputs\;
    }
}
\Return{$\mathbf{Z}^{(M)}$}\;
\end{algorithm}

\begin{table*}[!t]
    \caption{Ablation study of layer assignment strategy for foveated attention.}
    \label{tab:layer_assignment}
    \centering
    \resizebox{\linewidth}{!}{
    \begin{tabular}{l cccccccccccccc}
    \toprule
    Setting & OC & RC & OLUC & RLUC & OCC & OCL & OMS & OSR & AD & ECR & RP & RCCD & CCR & Avg. \\
    \midrule
    All layers & 25.0 & \best{43.0} & \best{41.0} & 80.5 & 37.2 & 26.1 & 63.3 & \best{37.6} & 69.0 & 76.0 & 53.0 & 38.3 & 43.0 & 48.7 \\
    Skip first 3 layers & \best{30.0} & 42.0 & 40.0 & \best{82.5} & \best{47.1} & \best{31.8} & \best{66.7} & 37.2 & \best{74.0} & \best{78.0} & \best{69.0} & \best{46.7} & \best{50.0} & \best{53.5} \\
    \bottomrule
\end{tabular}
}
\end{table*}

\begin{table*}[!t]
  \caption{Ablation study of the intent guidance strength $\alpha$ on XLRS-bench.}
  \label{tab:alpha}
  \centering
  \resizebox{\textwidth}{!}{%
  \begin{tabular}{lcccccccccccccc}
    \toprule
    Setting & OC & RC & OLUC & RLUC & OCC & OCL & OMS & OSR & AD & ECR & RP & RCCD & CCR & Avg. \\
    \midrule
    $\alpha=0.1$ & 25.0 & \best{42.0} & \best{41.0} & 82.0 & \second{47.4} & \second{33.0} & \best{66.7} & \second{37.4} & 74.0 & 76.0 & 67.0 & \second{46.7} & \best{51.0} & 53.0 \\
    $\alpha=0.2$ & \second{28.3} & 40.0 & 40.0 & \best{84.0} & \best{47.6} & 32.1 & \best{66.7} & 36.8 & 74.0 & 77.0 & 67.0 & \best{50.0} & 50.0 & 53.2 \\
    $\alpha=0.3$ & \best{30.0} & \best{42.0} & 40.0 & \second{82.5} & 47.1 & 31.8 & \best{66.7} & 37.2 & 74.0 & \best{78.0} & \best{69.0} & \second{46.7} & 50.0 & \best{53.5} \\
    $\alpha=0.4$ & \second{28.3} & \best{42.0} & \best{41.0} & \second{82.5} & 46.4 & 32.5 & 65.0 & 37.0 & 74.0 & \best{78.0} & \best{69.0} & \second{46.7} & \best{51.0} & 53.3 \\
    $\alpha=0.5$ & \best{30.0} & 41.0 & 40.0 & \second{82.5} & 45.9 & \best{33.1} & \best{66.7} & \best{37.6} & \best{76.0} & \best{78.0} & \best{69.0} & 43.3 & \best{51.0} & \second{53.4} \\
     \bottomrule
  \end{tabular}%
  }
\end{table*}

\begin{table*}[!t]
    \caption{Ablation study of affinity scoring performed before and after RoPE.}
    \label{tab:rope}
    \centering
    \resizebox{\linewidth}{!}{
    \begin{tabular}{l cccccccccccccc}
    \toprule
    Setting & OC & RC & OLUC & RLUC & OCC & OCL & OMS & OSR & AD & ECR & RP & RCCD & CCR & Avg. \\
    \midrule
    After RoPE & 23.3 & 42.0 & 38.0 & 81.0 & 46.4 & \best{32.8} & 66.7 & \best{38.2} & \best{76.0} & 75.0 & 67.0 & 45.0 & 48.0 & 52.3 \\
    Before RoPE & \best{30.0} & 42.0 & \best{40.0} & \best{82.5} & \best{47.1} & 31.8 & 66.7 & 37.2 & 74.0 & \best{78.0} & \best{69.0} & \best{46.7} & \best{50.0} & \best{53.5} \\
    \bottomrule
\end{tabular}
}
\end{table*}

\section{Extended Ablation Studies}
\label{app:ablation}
In this section, we present extended ablation studies to analyze additional design factors that may influence the performance of \textbf{\textcolor{fovisblue}{FOVIS}}, including the layer assignment strategy for foveated attention, the strength of intent guidance, and the formulation of affinity scoring. All experiments are conducted on XLRS-bench with FOVIS-2B built upon Qwen3-VL-2B.

\subsection{Layer Assignment for Foveated Attention}
\label{app:ablation_layer}
We study how the placement of foveated attention affects model performance. As shown in Table~\ref{tab:layer_assignment}, applying foveated attention to all layers leads to a noticeable drop in performance, achieving an average accuracy of 48.7\%. In contrast, skipping the first three layers and applying foveated attention only in subsequent layers improves the average accuracy to 53.5\%.
This result suggests that the early LLM layers play a critical role in establishing initial vision–language interactions and are responsible for receiving and integrating multi-level visual features injected by the DeepStack fusion mechanism. Applying Foveal Routing too early may bias the representations used by subsequent layers before sufficient cross-modal fusion is achieved. By retaining full attention in the first few layers, the model preserves global context and stabilizes feature alignment, allowing later layers to perform more effective content-aware routing over semantically enriched representations.

\subsection{Effect of Intent guidance strength \texorpdfstring{$\alpha$}{alpha}.}
\label{app:ablation_alpha}
We vary the hyperparameter $\alpha$ in the routing equation of the main paper
to study how the balance between Affinity-based scoring and
intent-guided scoring affects performance. As shown in
Table~\ref{tab:alpha}, performance is relatively stable across
the tested range, with average accuracy ranging from 53.0\% to 53.5\%. The best result of 53.5\% is obtained at $\alpha=0.3$, suggesting that a moderate level of question-aware guidance complements content-based routing without overwhelming
it. When $\alpha$ is too small, the intent signal is insufficient to steer routing toward task-relevant visual regions; when too large, the per-query affinity signal is diluted by the shared text prior, reducing the routing flexibility across different query positions.

\subsection{Effect of RoPE on affinity scoring.}
\label{app:ablation_RoPE}
When computing affinity scores for chunk routing,
query–chunk similarity measured after RoPE is strongly
entangled with positional relationships, which is undesirable
for semantic routing. We therefore compute affinity scores
using key and query representations before RoPE is applied.
As shown in Table~\ref{tab:rope}, this design improves
overall accuracy from 52.3\% to 53.5\%, confirming that
position-free representations yield more accurate semantic
chunk selection.

\begin{table}[t]
  \caption{Effect of chunk size $c$ and routing budget $k$ on XLRS-bench accuracy (\%).}
  \label{tab:chunk_topk}
  \centering
  \begin{tabular*}{\columnwidth}{@{\extracolsep{\fill}}lccc@{}}
    \toprule
    Chunk size $c$ & $k=3$ & $k=4$ & $k=5$ \\
    \midrule
    256 & 53.5 & 53.0 & 53.1 \\
    512 & 52.5 & 52.4 & 52.5 \\
    768 & 52.6 & 52.3 & 52.4 \\
    \bottomrule
  \end{tabular*}
\end{table}

\begin{table*}[!t]
  \caption{Full benchmark results on \textbf{XLRS}. "Avg." represents the average accuracy across sub-tasks.}
  \label{tab:full-xlrs}
  \centering
  \resizebox{\textwidth}{!}{%
  \begin{tabular}{l|cccccccc|ccccc|c}
    \toprule
    Method & \multicolumn{8}{c|}{Perception} & \multicolumn{5}{c|}{Reasoning} & \multirow{2}{*}{Avg.} \\
    \cmidrule(lr){1-1} \cmidrule(lr){2-9} \cmidrule(lr){10-14}
    Sub-tasks (L-3 Capability) & OC & RC & OLUC & RLUC & OCC & OCL & OMS & OSR & AD & ECR & RP & RCCD & CCR & \\
    \midrule
    \multicolumn{15}{l}{\textcolor{gray}{\textit{Closed-source MLLMs}}} \\
    Claude 3.7 Sonnet & 27.6 & 22.7 & 17.4 & 68.4 & 30.5 & 29.9 & 63.6 & 27.6 & 64.8 & 78.4 & 34.5 & 27.8 & 32.6 & 40.5 \\
    GPT-4o & 25.0 & 32.0 & 15.0 & 66.0 & 9.5 & 11.3 & 11.7 & 24.6 & 73.0 & 73.0 & 35.0 & 20.0 & 25.0 & 32.4 \\
    Gemini 2.5 Pro & \best{50.0} & 42.0 & 12.0 & 65.5 & 37.5 & 38.1 & 60.0 & 30.2 & 68.0 & 72.0 & 36.0 & 26.7 & 35.0 & 44.1 \\
    \midrule
    \multicolumn{15}{l}{\textcolor{gray}{\textit{Open-source MLLMs}}} \\
    LLaVA-OV-7B & 25.0 & 38.0 & 8.0 & 69.5 & 35.9 & 35.3 & 65.0 & 25.2 & \second{76.0} & \second{83.0} & 24.0 & 43.3 & 36.0 & 43.4 \\
    Qwen2.5-VL-7B & 33.3 & 40.0 & 31.0 & 77.0 & 40.6 & 40.5 & 66.7 & \second{36.2} & 68.0 & 72.0 & 27.0 & 38.3 & 45.0 & 47.4 \\
    Qwen3-VL-8B & 23.3 & \second{45.0} & 20.0 & \second{82.0} & \second{45.9} & \second{44.4} & 66.7 & 30.6 & 74.0 & 79.0 & 42.0 & \second{48.3} & \second{55.0} & 50.5 \\
    InternVL3-8B & 40.0 & 39.0 & 10.0 & 71.5 & 44.5 & 30.8 & 65.0 & 25.2 & \best{77.0} & 82.0 & 36.0 & 21.7 & 50.0 & 45.6 \\
    \midrule
    \multicolumn{15}{l}{\textcolor{gray}{\textit{Remote Sensing MLLMs}}} \\
    GeoChat & 16.7 & 29.0 & 2.0 & 23.0 & 21.1 & 16.8 & 35.0 & 24.2 & 33.0 & 43.0 & 10.0 & -- & 21.0 & 22.9 \\
    VHM & 18.3 & 33.0 & 5.0 & 38.5 & 27.5 & 25.4 & 35.0 & 33.0 & 53.0 & 58.0 & 39.0 & 26.7 & 34.0 & 32.8 \\
    \midrule
    \multicolumn{15}{l}{\textcolor{gray}{\textit{Remote Sensing UHR VQA Methods}}} \\
    GeoLLaVA-8K & 26.7 & 38.0 & \best{49.0} & 69.0 & 41.6 & 31.6 & 65.0 & 35.0 & 67.0 & 78.0 & \best{66.0} & \best{50.0} & 52.0 & \second{51.5} \\
    ZoomSearch & \second{46.7} & 42.0 & 12.0 & 70.5 & 44.5 & 35.8 & \second{75.0} & 32.2 & 74.0 & 82.0 & 29.0 & 43.3 & 37.0 & 48.0 \\
    ZoomEarth & 18.3 & 35.0 & 30.0 & 61.5 & 39.2 & 32.4 & 31.7 & 20.8 & 70.0 & 75.0 & 38.0 & 28.3 & 30.0 & 39.2 \\
    \midrule
    \textbf{\textcolor{fovisblue}{FOVIS-8B}} & 28.3 & \best{48.0} & \second{40.0} & \best{84.0} & \best{63.7} & \best{55.8} & \best{86.7} & \best{43.6} & \second{76.0} & \best{86.0} & \second{61.0} & 46.7 & \best{56.0} & \best{59.7} \\
    \bottomrule
  \end{tabular}%
  }
\end{table*}

\subsection{Chunk size and top-k.}
We study the joint effect of chunk size $c$ and top-$k$ in Table~\ref{tab:chunk_topk}. The best performance is achieved with $c=256$ and $k=3$, reaching 53.5\%. Smaller chunks consistently outperform larger ones: $c=256$ scores at least 53.0\% across all $k$, whereas $c=512$ and $c=768$ do not exceed 52.6\%. Finer-grained chunks provide more precise routing targets, enabling the gating mechanism to better localize task-relevant regions. Across all chunk sizes, performance peaks at $k=3$ and slightly declines as $k$ increases, indicating that in UHR remote sensing images, attending to more chunks introduces spatially distant and semantically irrelevant regions that act as noise rather than useful context.

\section{Full Experimental Results and Case Studies}
\label{sec:appendix_results}

\subsection{Detailed Benchmark Results}
\label{app:results_full}
The model comparison table in the main paper reports task-averaged scores for each benchmark. We provide the complete per-task results below for a more detailed comparison. All results in this section are obtained using the 8B configuration of our model.

\paragraph{Image resolution and latency protocol.}
For the standard benchmark evaluations reported in Table~1 of the main paper and detailed in Tables~\ref{tab:full-xlrs} and~\ref{tab:full-all-benchmark}, FOVIS and its Qwen3-VL-8B baseline use the default image pixel budget of Qwen3-VL, with $\texttt{max\_pixels}=4096^2$. Images exceeding this budget are resized while preserving their aspect ratios. The inference times in Table~1 are measured under this setting, whereas the resolution-scaling experiment in Figure~5 of the main paper adjusts $\texttt{max\_pixels}$ according to the evaluated resolution.

\paragraph{XLRS.}
Table~\ref{tab:full-xlrs} reports accuracy on all 13 sub-tasks of XLRS, organized into Perception (8 tasks) and Reasoning (5 tasks). \textbf{\textcolor{fovisblue}{FOVIS-8B}} achieves an average of 59.7\%, surpassing the previous best remote sensing method GeoLLaVA-8K by 8.2 points and its base model Qwen3-VL-8B by 9.2 points. The improvements are consistent across tasks, with notable gains on perception tasks requiring precise localization of small targets and on reasoning tasks that demand integrating evidence across spatially distant regions.

\paragraph{R\textsuperscript{3}-VQA, MME-RealWorld-RS, and LRS-VQA.}
Table~\ref{tab:full-all-benchmark} reports per-task results on these three benchmarks. On R\textsuperscript{3}-VQA, which poses a substantially harder evaluation by requiring multi-step reasoning over sparse and spatially distributed evidence, \textbf{\textcolor{fovisblue}{FOVIS-8B}} achieves the highest scores on three of the five reasoning types (CFR, CPR, and PR) with an overall average of 56.7\%, the highest among all open-source and remote sensing methods and competitive with the strongest closed-source baseline. The advantage is most evident on tasks involving hypothetical or predictive inference, where the model must jointly interpret multiple distant regions to derive an answer that is not directly observable. On the two perception-oriented benchmarks, MME-RealWorld-RS and LRS-VQA, \textbf{\textcolor{fovisblue}{FOVIS-8B}} also achieves the highest overall average (57.9\% and 34.1\%), ranking first on 4 of the 6 sub-tasks. These results confirm that native selective computation benefits both reasoning-heavy and perception-oriented evaluations across diverse UHR remote sensing scenarios.

\begin{table*}[!t]
  \caption{Full benchmark results on \textbf{R\textsuperscript{3}-VQA}, \textbf{MME-RealWorld-RS}, and \textbf{LRS-VQA}.}
  \label{tab:full-all-benchmark}
  \centering
  \resizebox{\textwidth}{!}{%
  \begin{tabular}{l|ccccc|c|ccc|c|ccc|c}
    \toprule
    \multirow{2}{*}{Method}
      & \multicolumn{6}{c|}{\textbf{R\textsuperscript{3}-VQA}}
      & \multicolumn{4}{c|}{\textbf{MME-RealWorld-RS}}
      & \multicolumn{4}{c}{\textbf{LRS-VQA}} \\
    \cmidrule(lr){2-7} \cmidrule(lr){8-11} \cmidrule(lr){12-15}
      & CR & CFR & SRR & CPR & PR & Avg.
      & Position & Color & Count & Avg.
      & FAIR & Bridge & STAR & Avg. \\
    \midrule
    \multicolumn{15}{l}{\textcolor{gray}{\textit{Closed-source MLLMs}}} \\
    Claude 3.7 Sonnet & 44.5 & 62.0 & 42.0 & 40.0 & 54.0 & 48.5 & 56.6 & 52.1 & 28.5 & 45.7 & 25.7 & 29.5 & 30.1 & 28.4 \\
    GPT-4o & 42.3 & 61.3 & 37.8 & 38.0 & 52.0 & 46.3 & 36.4 & 32.4 & 15.9 & 28.2 & 22.2 & 31.8 & 27.4 & 27.1 \\
    Gemini 2.5 Pro & \best{53.8} & \second{64.3} & \second{53.0} & \second{50.0} & \second{61.0} & \second{56.4} & 60.6 & 60.3 & \second{34.3} & 51.7 & 28.9 & 31.2 & 32.7 & 30.9 \\
    \midrule
    \multicolumn{15}{l}{\textcolor{gray}{\textit{Open-source MLLMs}}} \\
    LLaVA-OV-7B & 45.5 & 47.5 & 41.5 & 36.5 & 46.3 & 43.5 & 64.8 & 61.4 & 33.8 & 53.3 & 20.6 & \best{35.1} & 26.1 & 27.3 \\
    Qwen2.5-VL-7B & 43.3 & 55.0 & \best{54.0} & 45.0 & 50.0 & 49.5 & 55.9 & 48.5 & 18.6 & 41.0 & 23.9 & 34.2 & 30.2 & 29.4 \\
    Qwen3-VL-8B & 47.5 & 61.5 & 48.0 & 42.5 & 53.5 & 50.6 & 56.4 & 48.1 & 21.3 & 41.9 & \second{29.7} & 32.8 & \second{35.0} & \second{32.5} \\
    InternVL3-8B & 45.8 & 63.3 & 46.3 & 49.3 & 57.0 & 52.3 & \second{71.0} & 62.6 & 31.4 & 55.0 & 24.8 & 33.4 & 29.3 & 29.2 \\
    \midrule
    \multicolumn{15}{l}{\textcolor{gray}{\textit{Remote Sensing MLLMs}}} \\
    GeoChat & 36.0 & 48.0 & 44.0 & 37.5 & 50.0 & 43.1 & 31.4 & 28.3 & 24.7 & 28.1 & 20.2 & 24.5 & 13.8 & 19.5 \\
    VHM & 36.0 & 50.3 & 46.0 & 38.0 & 51.0 & 44.3 & 35.2 & 20.3 & 16.8 & 24.1 & 24.3 & 27.5 & 28.3 & 26.7 \\
    \midrule
    \multicolumn{15}{l}{\textcolor{gray}{\textit{Remote Sensing UHR VQA Methods}}} \\
    GeoLLaVA-8K & 41.0 & 53.3 & 50.0 & 44.0 & 45.0 & 46.7 & 34.9 & 27.9 & 22.3 & 28.4 & 21.8 & 29.2 & 26.4 & 25.8 \\
    ZoomSearch & 40.8 & 49.3 & 47.5 & 42.0 & 51.0 & 46.1 & 67.6 & \second{66.1} & \best{39.2} & \second{57.6} & 25.9 & 31.2 & 33.5 & 30.2 \\
    ZoomEarth & 38.0 & 59.0 & 35.3 & 44.3 & 41.3 & 43.6 & 55.5 & 48.8 & 27.6 & 44.0 & 20.0 & 23.2 & 21.6 & 21.6 \\
    \midrule
    \textbf{\textcolor{fovisblue}{FOVIS-8B}} & \second{50.0} & \best{68.5} & 50.0 & \best{52.0} & \best{63.0} & \best{56.7} & \best{75.0} & \best{68.1} & 30.7 & \best{57.9} & \best{32.0} & \second{34.4} & \best{35.9} & \best{34.1} \\
    \bottomrule
  \end{tabular}%
  }
\end{table*}

\subsection{Cases of \textbf{\textcolor{fovisblue}{FOVIS}}}
\label{app:cases}

\begin{figure*}[tp]
    \centering
    \includegraphics[width=\textwidth, height=0.95\textheight, keepaspectratio]{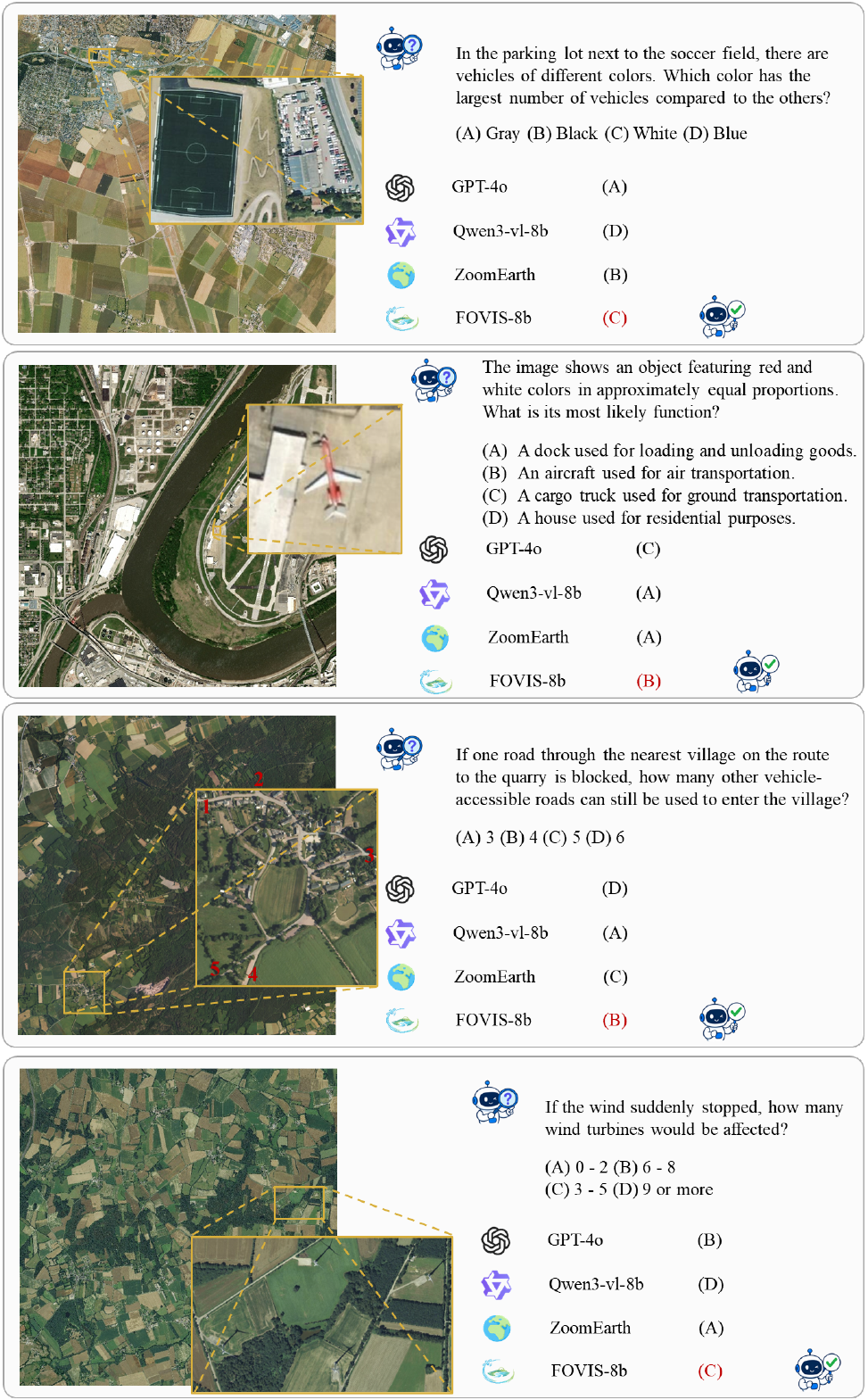}
    \caption{Additional qualitative examples on R\textsuperscript{3}-VQA.}
    \label{fig:case1}
\end{figure*}

\begin{figure*}[tp]
    \centering
    \includegraphics[width=\textwidth, height=0.95\textheight, keepaspectratio]{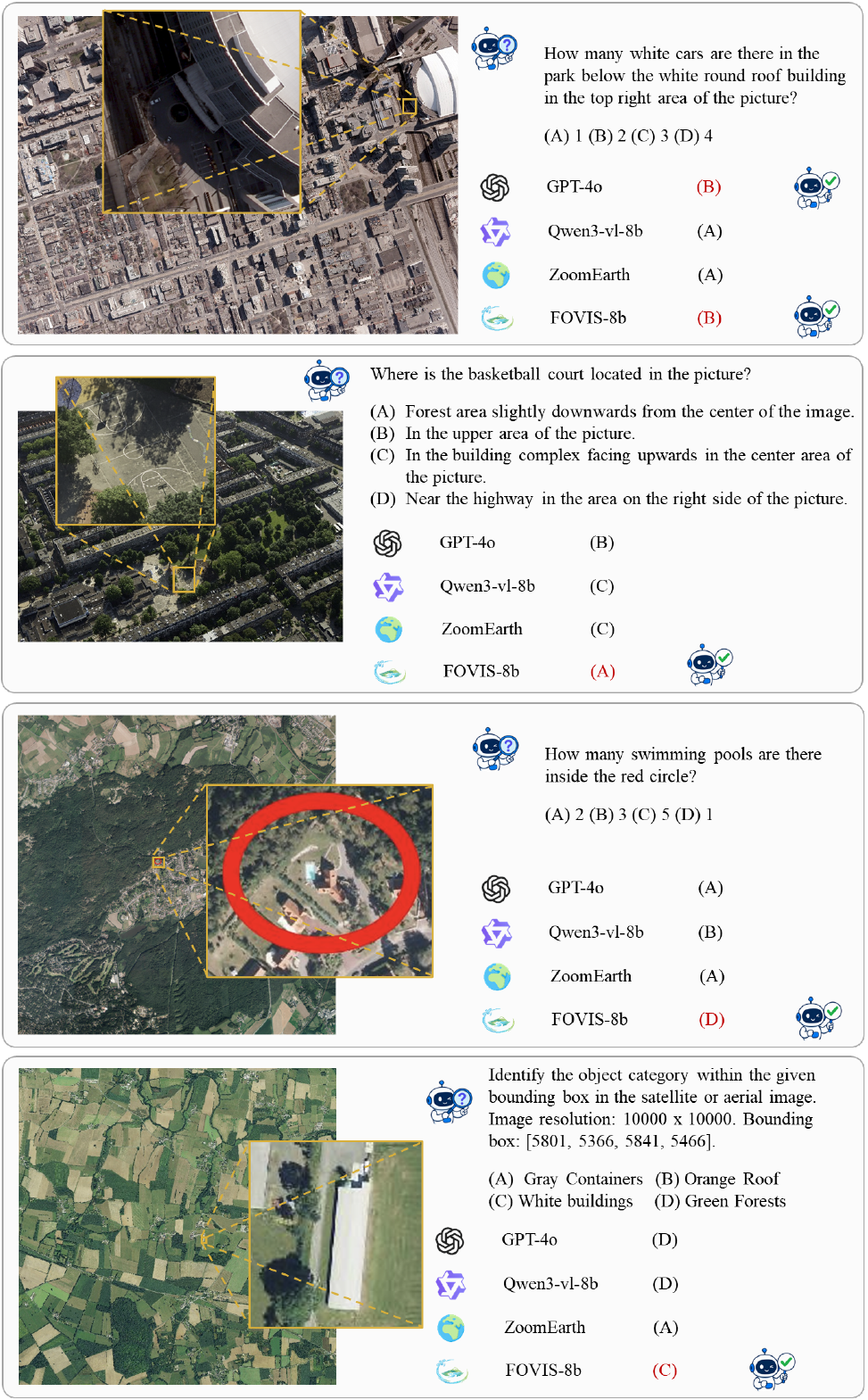}
    \caption{Additional qualitative examples on XLRS, MME-RealWorld-RS, and LRS-VQA.}
    \label{fig:case2}
\end{figure*}

\begin{figure*}[tp]
    \centering
    \includegraphics[width=\textwidth, height=0.95\textheight, keepaspectratio]{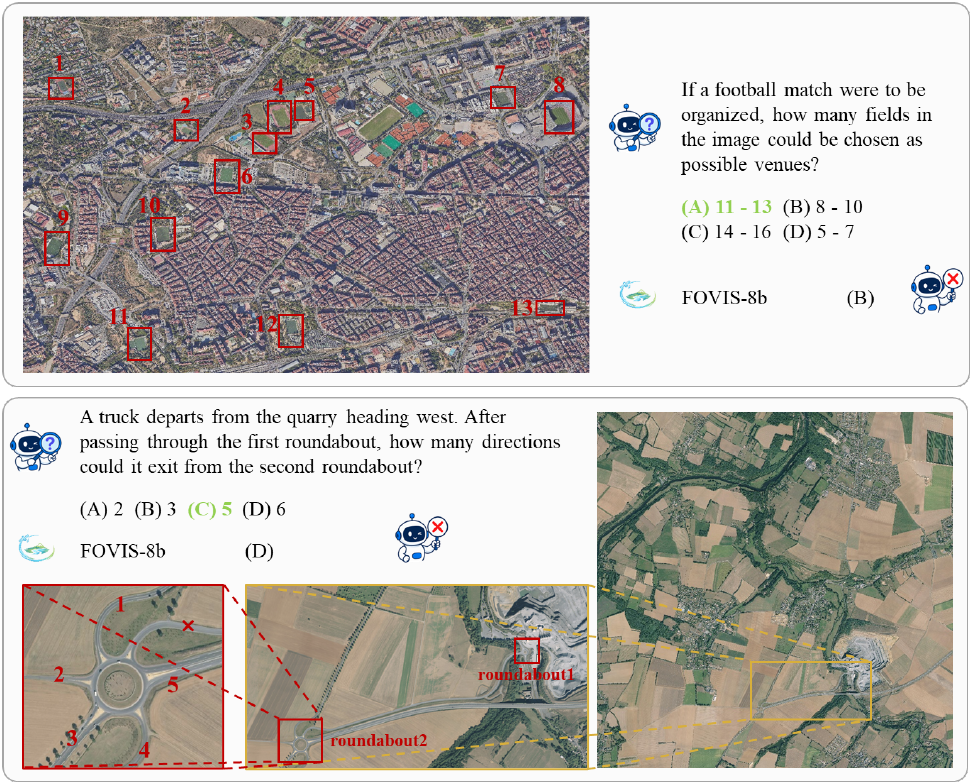}
    \caption{Failure case analysis.}
    \label{fig:case-failure}
\end{figure*}

In this subsection, we present additional qualitative examples from four benchmarks (Figures~\ref{fig:case1} and~\ref{fig:case2}). 
For each example, we compare \textbf{\textcolor{fovisblue}{FOVIS-8B}} with GPT-4o, its base model Qwen3-VL-8B, and a representative remote sensing UHR VQA method, ZoomEarth. 
We also analyze two failure cases in Figure~\ref{fig:case-failure}, 
where errors relate to the fixed top-$k$ routing budget for broad-coverage queries, and to reasoning chains involving inference patterns not yet covered by the current training curriculum.

